# Finite Energy and Unbounded Cumulative Reward in Sequential Decision-Making with Paid Observations

**Koffka Khan**
Department of Computing and Information Technology, The University of the West Indies
St. Augustine, Trinidad and Tobago
koffka.khan@sta.uwi.edu

## Abstract

When can a decision maker earn unbounded cumulative reward on a finite budget? Even a fixed policy with constant accuracy can do so. We study independent binary tasks with known observation laws, paid sampling and free waiting. We characterise divergence to positive infinity for three cumulative scores, based on expected, conditional and realised rewards. With an exogenous random environment, the maximum probability of pathwise success under any positive hard budget equals the probability that the corresponding series test holds. For a restricted Boltzmann sensor with an independent start and stakes bounded away from zero, almost-sure divergence of the realised score to positive infinity is feasible if and only if $a_i + c_i/(\gamma_i d_i^2)$ approaches zero along a subsequence for almost every profile. Here $a_i$ is the activation price, $c_i$ the sweep price, $\gamma_i$ the spectral gap and $d_i$ the equilibrium alignment. Under our local reset accounting, a positive temperature floor and uniformly imperfect alignment preclude even divergent expected reward for bounded stakes. Eight computational studies distinguish model predictions, simulations and measured processing time.

## 1 When does cumulative reward grow without bound?

A service operator chooses between two repairs. Each is equally likely to be correct, independently across calls. A correct choice earns one unit and an error loses one. A diagnostic test identifies the correct repair with probability $5/8$ independently on each call. Following every test earns $1/4$ per call on average. By the strong law the cumulative reward tends to positive infinity almost surely. The policy and its accuracy stay fixed.

Can this happen with finite expenditure? Let activation be free. Charge $1/i^2$ joules per test on call $i$ for $i \geq 2$. One test per call costs a finite sum. Now let each test on call $i$ have accuracy $(1 + 1/i)/2$, with independent errors. Following one test per call earns $1/i$ in expectation, so the expected cumulative reward still diverges.

**Can any policy turn this expectation into sustained gains?** In the second example, every policy has zero probability of both spending finitely and driving the realised score to positive infinity, even with adaptive testing and feedback. The obstacle is the cost of reliable evidence.

We count signed rewards against a fixed baseline. Sustained growth means eventually staying above every finite level, allowing setbacks. Whether a controller can keep improving its accuracy or intelligence is a separate question.

# 2 Prior work and the scope of the question

## 2.1 Generalisation, structure and the objective

The No Free Lunch results of Wolpert for learning and of Wolpert and Macready for optimisation depend on how problems are weighted. In finite optimisation, uniform averaging over all objective functions gives the same distribution of observed values for nonrevisiting algorithms at a fixed evaluation count.[1]

Jia and colleagues restate a worst-case sample lower bound for agnostic reinforcement learning. Lattimore, Hutter and Sunehag show that some infinite environment classes permit finite sample guarantees. In both settings one must specify the information available to a learner before assigning an energy cost to its decisions.[2]

A second issue concerns the objective. An arbitrary corruption of observed reward can prevent identification of the true reward. We fix a signed payoff and reveal each committed outcome faithfully. The model leaves the choice of a legitimate welfare measure to the application.[3]

## 2.2 What changes at an infinite horizon?

Sequential testing supplies the local trade-off between accuracy and the number of observations. Its symmetric binary form also describes adaptive majority voting. Finite crowdsourcing models address Bayesian stopping, acquisition and allocation across multiple items. We use these ideas to compute a finite comparison in Section 8.[4]

Costly bandits trade the expense of observing rewards against regret. Here each task offers repeated observations before one irrevocable action. Future tasks have fresh latent states. Within a task the same inference can support several interventions, and their combined effect determines the stake.[5]

Constrained total-reward Markov decision processes provide a natural comparison. For example, the convex formulation of Dufour and Genadot imposes a boundedness condition on positive reward integrals. Our question concerns precisely the possibility of divergence. We keep finite-prefix expectations separate from limits of random signed sums.[6]

**Contribution.** We classify three forms of cumulative reward under a common lifetime budget. The classification separates entry prices from the cost of reliable evidence and includes adaptive stopping. A pair of sensors with equal equilibrium accuracy then shows how the rate of acquiring fresh evidence can change which goals are feasible.

---

[1] Wolpert, “Lack of a Priori Distinctions” (1996), and Wolpert and Macready, “No Free Lunch” (1997), theorem 1.

[2] Jia et al., “Agnostic Reinforcement Learning” (2023), proposition 1, and Lattimore et al., “Sample-Complexity” (2013).

[3] Everitt et al., “Corrupted Reward Channel” (2017), theorem 11.

[4] Wald and Wolfowitz, “Optimum Character” (1948), Hu and Frazier, “Bayes-Optimal Effort” (2016), and Li et al., “Optimal Stopping” (2021).

[5] Tucker et al., “Costly Reward Observations” (2023), and Schur et al., “Price of Knowledge” (2026).

[6] Dufour and Genadot, “Convex Programming Approach” (2020), assumption B.1.

### 2.3 Sequential evidence, gambling and correlated sensors

**Allocation over time.** Buying Data over Time studies dynamic inference with a replenishing budget. Finite-horizon sensing trades accuracy against the time left to exploit a decision. In contextual bandits with paid observations, Gong and Zhang show how a free observation budget changes regret rates.[7] Here a price may fall over time, but the original allocation is never replenished. There is no deadline. This makes the distribution of cheap opportunities across the tail of the sequence decisive.

**Risk and information.** Kelly’s logarithmic growth criterion connects betting to the value of a signal. In large financial markets, Kabanov and Kramkov give criteria involving accumulated squared normalised drift. In game-theoretic probability, Vovk relates disagreement between forecasts to the capital attainable by betting strategies.[8] These results motivate the use of squared posterior bias. Here a controller buys evidence, can stake more than its accumulated score and can incur a deficit. Sections 5.5 and 5.6 first exclude repeated exposure to ruin on successful paths, then apply a logarithmic bound. This step allows additive signed rewards without imposing a collateral constraint.

**The role of a Boltzmann machine.** Energy-based methods in reinforcement learning have represented action values and policies.[9] Our device plays a different role. A hidden environmental sign drives a sensor through a fixed coupling. The controller pays to observe its output, and the interaction continues to introduce evidence. The model specifies the couplings analytically. There is no training phase.

Analysis of alternating Gibbs sampling relates couplings to mixing. Work on restricted Boltzmann machines studies the trade-off between modelling accuracy and sampling efficiency. Physical sensing theory also describes the loss of independent samples as cooperative responses slow down.[10] These precedents make a comparison based on equilibrium accuracy alone inadequate.

**What needs a separate proof?** For a stationary reversible chain and a bounded observable, a sample size proportional to the inverse spectral gap and inverse squared separation suffices at fixed error tolerance. Sequential tests for Markov data also address stopping.[11] We ask whether rewards across heterogeneous tasks can grow without bound on one finite budget. Section 11 bounds the value of the entire stopped record from an independent start and gives a matching feasibility test. A short observation can support conditional gains even when a typical refresh remains costly.

---

[7] Immorlica, Kash and Lucier, “Buying Data” (2021), Ferrari, Zhao and Scaglione, “Utility Maximizing” (2017), and Gong and Zhang, “Cost of Information” (2026).

[8] Kelly, “New Interpretation” (1956), Kabanov and Kramkov, “Asymptotic Arbitrage” (1998), section 7, proposition 11, and Vovk, “Merging of Opinions” (2009), theorem 2.

[9] Sallans and Hinton, “Factored States and Actions” (2004), and Heess, Silver and Teh, “Energy-Based Policies” (2013).

[10] Tosh, “Mixing Rates” (2016), Dabelow and Ueda, “Three Learning Stages” (2022), and Skoge, Meir and Wingreen, “Dynamics of Cooperativity” (2011).

[11] Gyori and Paulin, “Hypothesis Testing” (2016), proposition 3.2, and Sethi et al., “Sequential Testing” (2026).

# 3 A sequential decision model with paid observations

## 3.1 Tasks and information

Tasks arrive in the known order $i = 1,2,\ldots$. The hidden state $X_i$ is a fair sign. States are independent. For each task the controller may skip, or pay an activation charge $a_i \geq 0$ and buy one or more probes at price $c_i > 0$ each. The $j$th probe returns a sign $Y_{ij}$ with

$$\Pr(Y_{ij} = X_i \mid X_i) = 1 - q_i, \qquad d_i = 1 - 2q_i, \qquad 0 < d_i < 1. \tag{1}$$

Write $Y_{ij} = X_i \xi_{ij}$. The noise signs are mutually independent and independent of the states and policy seed, with $\Pr(\xi_{ij} = -1) = q_i$. The controller knows all prices, the signal strengths $d_i$ and the finite stakes $w_i > 0$. Each request precedes its response. The controller uses an independent seed and the observed history to decide whether to request another probe. The probe count $\tau_i$ is therefore a stopping time. We require $\tau_i < \infty$ almost surely on every task. A skip has $\tau_i = 0$, action $U_i = 0$ and no label. An active task ends with a choice $U_i \in \{-1,1\}$, after which the state is revealed. There is no free preview of the current state.

$$C_i = a_i \mathbf{1}_{\{\tau_i > 0\}} + c_i \tau_i, \qquad R_i = w_i U_i X_i, \qquad S_n = \sum_{i=1}^{n} R_i. \tag{2}$$

This is a partially observed Markov decision process with a known observation model. With a hard budget, a sufficient state consists of task index, activation status, remaining budget and posterior mean $m$ of the current sign. A probe updates $m$ by (5). Committing gives expected reward $w_i U_i m$ and moves to a fresh task. The learner infers the current hidden state. The observation law is known throughout. Policies may use the full history.

## 3.2 Accounting and feedback

A cluster of $m$ sites that require one common decision, each worth $v$, has stake $mv$. The activation charge includes any fixed deployment cost, including site costs that must be paid together. Multiple agents may pool their probes if the stated channel law holds and all their charges are counted. Sharing across independent tasks conveys no information about the next state.

Write $\mathcal{F}_i$ for the history immediately before the outcome of task $i$, including revealed parameters, policy randomisation, all probes and the chosen action. For a skip, use the history at the skip decision. Define

$$M_i = \mathbb{E}[X_i \mid \mathcal{F}_i], \qquad \mu_i = U_i M_i, \qquad A_n = \sum_{i=1}^{n} w_i \, \mu_i. \tag{3}$$

Thus $A_n$ records what the decisions were worth in conditional expectation at commitment. We have $\mathbb{E}S_n = \mathbb{E}A_n$ for every finite $n$. The two sequences can have different limiting behaviour. Skipping and waiting cost nothing. All charges are undiscounted.

# 4 Three necessary and sufficient conditions

Fix one unit of gain and one unit of energy. All quantities below are numerical values in these units. With $C = \sum_i C_i$, consider three goals.

**Mean gain (M).** Some policy has $\mathbb{E}C < \infty$ and $\mathbb{E}S_n \to +\infty$.

**Conditional gain (P).** Some policy has $\mathbb{E}C < \infty$ and $A_n \to +\infty$ almost surely.

**Realised gain (R).** Some policy has $\mathbb{E}C < \infty$ and $S_n \to +\infty$ almost surely.

P uses the conditional gain after the action and before the outcome. A limit of positive infinity requires eventually staying above each finite level. A large supremum alone does not meet this requirement. Introduce four quantities computed before any data arrive.

$$f_i = a_i + c_i, \quad b_i = \frac{c_i}{d_i^2}, \quad h_i = \min\left(w_i, \frac{w_i^2}{b_i}\right), \quad z_i = \min(1, h_i). \tag{4}$$

Here $f_i$ is the price of a first observation. The scale $b_i$ measures the probe expenditure needed for constant predictive advantage. The term $h_i$ accounts for the available stake and the price of weak evidence. Capping it at one prevents rare large stakes from dominating a statement about typical paths.

**Theorem 1.** Each goal holds if and only if the corresponding series in Table 1 diverges for every real $L \geq 1$. All restrictions within a row apply simultaneously.

**Table** 1. Tests for finite expenditure and unbounded gain. Each sum runs over the indicated tasks.

| Goal | Eligible indices | Required series |
| --- | --- | --- |
| M Mean | $h_i > Lf_i$ | $\displaystyle\sum_{i:\, h_i > Lf_i} h_i = \infty$ |
| P Conditional | $z_i > Lf_i$ | $\displaystyle\sum_{i:\, z_i > Lf_i} z_i = \infty$ |
| R Realised | $z_i > Lf_i$ and $b_i < 1/L$ | $\displaystyle\sum_{i:\, z_i > Lf_i,\, b_i < 1/L} z_i = \infty$ |

For M, a policy can meet any prescribed positive expected budget. For P and R, a deterministic choice of probe counts can meet any prescribed positive hard budget, meaning $C \leq B$ on every path. If the P or R test fails, even joint occurrence of the corresponding divergence and $C < \infty$ has probability zero under every admissible policy.

**Interpretation.** The tests are nested. On a fixed set of indices, capping each finite $h_i$ at one preserves divergence. The P filter adds exactly $f_i < 1/L$ to the M filter, excluding costly bets that pay off in expectation through rare participation. The R filter further requires cheap reliable evidence.

# 5 Proof of Theorem 1

## 5.1 Two bounds for one task

Suppress the task index. Let $p = \Pr(\tau > 0)$, $K = \mathbb{E}C_i$ and $g = w\mathbb{E}|M|$. The posterior mean starts at zero, even given previous outcomes. For current mean $m$, Bayes’ rule after a probe with value $y$ gives

$$m' = \frac{m+dy}{1+dmy}, \qquad \Pr(Y = y \mid m) = \frac{1+dmy}{2}. \tag{5}$$

The posterior is a bounded martingale. Substitution yields

$$\mathbb{E}[(m' - m)^2 \mid m] = \frac{d^2(1-m^2)^2}{1-d^2m^2} \leq d^2. \tag{6}$$

Sum the orthogonal increments up to $\tau \wedge n$ and let $n$ increase. The left side converges by bounded convergence and the expected count by monotone convergence. Cauchy–Schwarz, applied on activation, gives

$$\mathbb{E}M^2 \leq d^2\mathbb{E}\tau \leq K/b, \qquad g \leq wp, \qquad g^2 \leq w^2pK/b. \tag{7}$$

**Lemma 1.** If $h \leq Lf$ with $L \geq 1$, then $g \leq LK$. Indeed $pf \leq K$. When $h = w$, use $g \leq wp$. When $h = w^2/b$, use $g^2 \leq hpK \leq LK^2$. These bounds apply to policies with arbitrary stopping rules and past feedback.

## 5.2 A constructive lower bound

**Lemma 2.** For a fixed odd number $n = 2j + 1$ of probes, the majority decision has expected signed correctness

$$F_n(d) = \mathbb{E}[UX] = \mathbb{E}|M| \geq \frac{1}{3}\min\{1, d\sqrt{n}\}. \tag{8}$$

**Proof.** Majority agrees with the sign of the posterior mean. The advantage equals twice the probability of a correct majority, less one. Differentiating this expression once with respect to $d$ cancels adjacent terms of the binomial sum and gives

$$F_n{}'(d) = n\binom{2j}{j}4^{-j}(1 - d^2)^j, \qquad F_n(0) = 0. \tag{9}$$

For $j \geq 1$, the central coefficient divided by $4^j$ is at least $1/(2\sqrt{j})$ by induction, using successive ratio $(2j + 1)/(2j + 2)$. On $0 \leq d \leq 1/\sqrt{n}$ the last factor is at least $1 - j/n \geq 1/2$. Hence the derivative is at least $\sqrt{n}/3$ there. Integrate and use monotonicity. For $n = 1$ the assertion follows from $F_1(d) = d$.

## 5.3 Mean and conditional gains

**Necessity for M.** If the M series is finite for some $L$, Lemma 1 controls the excluded indices. On included indices, (7) gives $g_i \le h_i$ when $h_i = w_i$, and $g_i \le \sqrt{h_i K_i} \le (h_i + K_i)/2$ otherwise. Therefore

$$\sum_i w_i \, \mathbb{E}|M_i| \le (L+1)\mathbb{E}C + \sum_{h_i > L f_i} h_i. \tag{10}$$

A finite right side rules out M. The same estimate holds on any deterministic subset of tasks.

**Necessity for P.** Fix a policy of finite expected cost. Suppose the P series is finite for some $L$. On $f_i < 1/L$, the two inclusion rules agree. Summability of $z_i$ on the included set implies summability of $h_i$ there, since only finitely many terms can reach one and each is finite. Apply (10) on this cheap subset. The absolute conditional gains sum to a finite random variable almost surely. Only finitely many of the remaining tasks can be activated at finite cost.

**Common construction.** Fix $\lambda \ge 1$ and apply the relevant test with $L = 32\lambda^2$. Use $t_i = h_i$ for M and $t_i = z_i$ for P. On each eligible task set

$$x_i = \frac{t_i}{4\lambda w_i}, \qquad n_i = \text{smallest positive odd integer at least } (x_i/d_i)^2. \tag{11}$$

The count is at most $(x_i/d_i)^2 + 2$. Since $t_i \le w_i^2/b_i$, buying the batch and voting by majority gives, by Lemma 2,

$$a_i + c_i n_i \le 2f_i + b_i x_i^2 \le \frac{t_i}{8\lambda^2}, \qquad \mathbb{E}R_i \ge \frac{t_i}{12\lambda}. \tag{12}$$

For the cost bound, eligibility gives $2f_i < t_i/(16\lambda^2)$, while the choice of $x_i$ gives $b_i x_i^2 \le t_i/(16\lambda^2)$. For the gain bound, $x_i \le 1$ and $d_i\sqrt{n_i} \ge x_i$. Thus a larger $\lambda$ reduces the guaranteed gain in proportion to $1/\lambda$, while the cost bound falls in proportion to $1/\lambda^2$.

For successive $\lambda_j = \lambda_0 2^j, j \ge 1$, take disjoint finite blocks in increasing order. In each block take eligible tasks until the sum of $t_i$ first reaches $\lambda_j$. Divergence ensures such a finite block beyond any earlier endpoint. Skip all other tasks.

**Sufficiency for M.** If a block has mass $H$, play the whole block with probability $\lambda_j/H$, using an independent coin. Its expected gain is at least $1/12$ and its expected cost at most $1/(8\lambda_j)$. Choose $\lambda_0$ large enough for the budget. Every increment has nonnegative mean, so the full sequence of prefix expectations diverges.

## 5.4 Conditional gains on individual paths

**Sufficiency for P.** Use every selected block. Since $t_i = z_i \leq 1$, its mass lies between $\lambda_j$ and $\lambda_j + 1$. Equation (12) bounds its cost by $1/(4\lambda_j)$ on every path. The majority decision gives $w_i\mu_i = w_i|M_i|$. For $n_i = 1$, this is the constant $w_i d_i \geq t_i/(4\lambda_j)$. For larger counts define $Z_i = w_i|M_i|$, and in the one-probe case put $Z_i = t_i/(4\lambda_j)$.

The independent variables $Z_i$ lie below the actual conditional gains. For $n_i > 1$ we have $x_i > d_i$, hence $n_i \leq 3(x_i/d_i)^2$. By (7) and (12), in both cases

$$\mathbb{E}Z_i \geq \frac{t_i}{12\lambda_j}, \qquad \mathbb{E}Z_i^2 \leq \frac{3t_i^2}{16\lambda_j^2}. \tag{13}$$

Block means are at least $1/12$. Summing the variance bound over a block gives at most $3/(8\lambda_j)$ because $t_i^2 \leq t_i$. These bounds are summable in $j$. The centred block sums therefore have a convergent series almost surely by the square-integrable martingale convergence theorem. The uncentred sums diverge, and nonnegativity extends this to every prefix.[12]

## 5.5 Why realised reward needs a stronger test

Suppose the R series is finite for some $L$. Fix a policy with $\mathbb{E}C < \infty$. Partition the tasks into $I = \{i: b_i < 1/L,\ f_i < 1/L\}$ and its complement. On $I$, the P necessity argument and (10) give finite total expected absolute conditional gain. On $I^c$, either (7) applies with $b_i \geq 1/L$, or $\mathbb{E}M_i^2 \leq p_i \leq LK_i$ since $f_i \geq 1/L$. Thus

$$\sum_{i\in I} w_i\, \mathbb{E}|\mu_i| + \sum_{i\notin I} \mathbb{E}\,\mu_i^2 < \infty. \tag{14}$$

In particular, (14) bounds the expected sum of the absolute biases on $I$ whenever the accepted stakes exceed one there. On $I^c$, only squared biases need be summable. A bound on squared conditional bias alone permits an infinite sum of small positive biases. The remaining step is to show why a learner cannot convert those biases into sustained growth of the realised score by varying the stakes it accepts.

**Oversized actions.** Write $v_i = w_i|U_i|$. On a path with $S_n \to +\infty$, eventually $S_{i-1} \geq 1$. Whenever $v_i > S_{i-1} \geq 1$, (14) ensures $|\mu_i| \leq 1/2$ apart from finitely many exceptions, almost surely. Indeed, each exception costs at least $1/2$ in the first random sum underlying (14) or at least $1/4$ in the second. Finite expectation implies both sums are finite almost surely.

[12] Durrett, Probability (2019), chapters 2 and 4, for convergence of independent series, Kronecker’s lemma and martingale convergence.

## 5.6 A logarithmic bound for adaptive decisions

At each such oversized action with small bias the conditional probability of a loss is at least $1/4$. A loss sends the score below zero. The probability of avoiding losses at the first $k$ such actions after a given date, with all $k$ occurring, is at most $(3/4)^k$ by successive conditioning. Taking a countable union over dates shows that only finitely many such actions occur on paths tending to positive infinity, up to a null event.

**Stopping before a possible deficit.** Start at any fixed index $m$ with capital $V_{m-1} = \max(0, S_{m-1})$. Add the original gains, freezing forever just before a step with $v_i > V_{i-1}$. The process stays nonnegative. On any unfrozen step put $x = v_i/(1 + V_{i-1})$. Conditional on $\mathcal{F}_i$, the expected increment of $\log(1 + V)$ is

$$\ell(x, \mu_i) = \frac{1+\mu_i}{2}\log(1 + x) + \frac{1-\mu_i}{2}\log(1 - x). \tag{15}$$

This expression is zero for a skip. For $i \in I$, the elementary logarithm bound gives $\ell \leq x\mu_i \leq w_i|\mu_i|$. On the complement maximise over $-1 < x < 1$. The maximum at $x = \mu_i$, interpreted by continuity at the endpoints, satisfies the familiar logarithmic growth bound.[13]

$$\ell(\mu_i, \mu_i) = \frac{1+\mu_i}{2}\log(1 + \mu_i) + \frac{1-\mu_i}{2}\log(1 - \mu_i) \leq \mu_i^2. \tag{16}$$

The inequality follows from $\log(1 + u) \leq u$. After freezing the increment is zero. Summing and using (14) yields $\sup_{n \geq m} \mathbb{E}\log(1 + V_n) < \infty$. All finite prefixes are integrable since the stakes are deterministic and finite. Fatou’s lemma precludes divergence of this nonnegative logarithm on any event of positive probability.

On every successful path outside the exceptional null set, some deterministic starting index has positive initial capital and no subsequent freeze. The countable union over $m$ therefore rules out success. This proves necessity for R.

**Localisation.** For both pathwise converses, combine activation and the first probe into one charge. Start with an integer budget $B$. If the next charge would exceed the balance, skip an inactive task or commit immediately on an active one. Skip every subsequent task. The charge test uses only observed information, so the posterior is unchanged until a purchase is blocked. The capped policy has finite expected cost and agrees with the original on $\{C \leq B\}$. Taking the union over positive integers proves the asserted zero probability on the entire finite-cost event.

[13] Kelly, “New Interpretation” (1956), 917–926, relates logarithmic growth to information. The stopping argument here uses realised scores.

## 5.7 Constructing policies with sustained realised gains

Assume the R series diverges for every $L$. Fix any budget $B > 0$. Two constructions cover all possible stake sequences.

**Large stakes.** First suppose that for arbitrarily large $L$ an eligible task has $w_i \geq 1$. On those tasks $f_i$ and $b_i$ can be made simultaneously as small as desired. Each finite prefix is eventually excluded because $f_i > 0$. Choose increasing indices $i_j$ and use the smallest positive odd count satisfying

$$n_{i_j} \geq 2(j+1)\log(2)/d_{i_j}^2. \tag{17}$$

The charge is at most $2f_{i_j} + 2(j+1)\log(2)b_{i_j}$, which we can make at most $B2^{-j}$ for each $j \geq 1$. Hoeffding’s inequality bounds the error probability by $2^{-j-1}$. Only finitely many errors occur almost surely. Their combined loss is finite on each such path, while subsequent gains are at least one each.[14]

**Small stakes.** Otherwise, for all large $L$ the eligible tasks have $w_i < 1$. Repeat the P block construction with the R restrictions and $t_i = z_i$. Replace $x_i$ in (11) by $y_i = \max(x_i, w_i)$. Now $b_i w_i^2 \leq t_i/(32\lambda_j^2)$. For $t_i = w_i$ use $b_i < 1/(32\lambda_j^2)$ and $w_i < 1$. For $t_i = w_i^2/b_i$ use $b_i w_i^2 = b_i^2 t_i$. Hence

$$C_i \leq 2f_i + b_i x_i^2 + b_i w_i^2 \leq \frac{5t_i}{32\lambda_j^2}. \tag{18}$$

The block charges sum to at most $5/(16\lambda_0)$. Increase $\lambda_0$ if needed. By Lemma 2 the expected reward $g_i^*$ is at least both $t_i/(12\lambda_j)$ and $w_i^2/3$. Thus $G_n = \sum_{i \leq n} g_i^*$ diverges and $\mathrm{Var}(R_i) \leq 3g_i^*$, with both sides zero on skipped tasks. The rewards are independent under this deterministic schedule. Consequently

$$\sum_i \frac{\mathrm{Var}(R_i)}{(1+G_i)^2} \leq 3\int_0^\infty (1+x)^{-2}\, dx = 3. \tag{19}$$

The centred series divided termwise by $1 + G_i$ converges almost surely. Kronecker’s lemma gives $(S_n - G_n)/(1 + G_n) \to 0$ almost surely. This proves R and completes the theorem.

[14] Hoeffding, “Probability Inequalities” (1963), theorem 2, applied to the negatives of the signs multiplied by the correct label.

# 6 What separates the three criteria?

## 6.1 A simple boundary for nonvanishing stakes

**Corollary 1.** Suppose $\inf_i w_i > 0$. There is a policy with realised gain tending to positive infinity almost surely at finite energy exactly when

$$\liminf_{i \to \infty} \left( a_i + \frac{c_i}{d_i^2} \right) = 0. \tag{20}$$

**Proof.** Since $c_i \leq b_i$, any subsequence with $a_i + b_i \to 0$ has $f_i \to 0$. On that subsequence $z_i$ is eventually bounded below by a positive constant. Every R sum therefore diverges. Conversely an R-eligible task has $f_i < 1/L$ and $b_i < 1/L$. Such tasks for arbitrarily large $L$ imply (20).

**Corollary 2.** For deterministic profiles, P also characterises divergence of expected prefix gains under every strictly positive hard budget, with a policy allowed to depend on the budget. Sufficiency follows from the nonnegative conditional gains of Section 5.4 and monotone convergence. For necessity take a failed P test and a hard budget below $1/L$. This excludes all tasks with $f_i \geq 1/L$. Equation (10) bounds the rest.

## 6.2 Four examples

**Example 1. Rare participation.** Set $w_i = i^2$, $a_i = 0$, $c_i = 1$ and $d_i = 1/2$. Buy one probe independently with probability $i^{-2}$. Each task contributes half a unit in expectation and total expected expenditure is finite. Every path with finite expenditure has finitely many activations. The M condition holds and P fails.

**Example 2. Weak evidence.** Take $w_i = 1$, $a_i = 0$, $d_i = i^{-3/4}/2$ and $c_i = i^{-3/2}$. A single probe per task gives a deterministic conditional gain $d_i$. Its sum diverges and the energy sum converges. Yet $b_i = 4$, so R fails. The second example in Section 1 has the same obstruction with $b_i = 1$.

**Example 3. Repetition is essential.** For $i \geq 2$ take $w_i = d_i = i^{-1}$ and $a_i = c_i = i^{-3}$. One probe per task can contribute at most $\sum_i i^{-2}$ in expected gain. Taking odd counts asymptotic to $i^2/(\log i)^2$ makes cost summable and expected gains at least a constant times $1/(i \log i)$ eventually. The independent rewards have summable variances. Their centred sum converges almost surely, so the realised score diverges.

**Example 4. Reuse changes feasibility.** Let $a_i = 0$, $c_i = 1/i$ and $d_i = 1/(2i)$. For a single beneficiary of unit value, $h_i/f_i = 1/4$ and even M fails. If the decision covers $i$ beneficiaries at the same price, then $w_i = i$ and $h_i = i/4$. Both M and P hold. Yet $b_i = 4i$ rules out R.

**Sharing across tasks.** Allow later commitments without probes. If $w_i = c_i = 1$, $a_i = 0$ and all tasks share one unknown sign, one paid episode and its revealed label suffice for perfect later decisions. With independent signs the same free guesses carry no conditional advantage.

### 6.3 Power laws and the value of reuse

Suppose the primitives are comparable above and below to the following powers, with $s \geq 0$ and $r = +\infty$ denoting zero activation charge.

$$w_i \asymp i^g, \quad d_i \asymp i^{-s}, \quad c_i \asymp i^{-p}, \quad a_i \asymp i^{-r}. \tag{21}$$

Put $u = \min(r, p)$ and $m = \min(g, 2g + p - 2s)$. Then $f_i \asymp i^{-u}$, $h_i \asymp i^m$ and $b_i \asymp i^{2s-p}$. Theorem 1 reduces to

$$\begin{matrix} \mathrm{M} & \Leftrightarrow & (m \geq -1) \wedge (m + u > 0), \\ \mathrm{P} & \Leftrightarrow & \mathrm{M} \wedge (u > 0), \\ \mathrm{R} & \Leftrightarrow & \mathrm{P} \wedge (p > 2s). \end{matrix} \tag{22}$$

Indeed, $h_i/f_i$ must grow without bound and the mass $h_i$ must have divergent sum. Replacing $h_i$ by $z_i$ changes its exponent to $\min(0, m)$. The last filter requires $b_i \to 0$. These comparisons also resolve equality cases. For example $m = -1$ can succeed, whereas $m + u = 0$ leaves the efficiency ratio bounded.

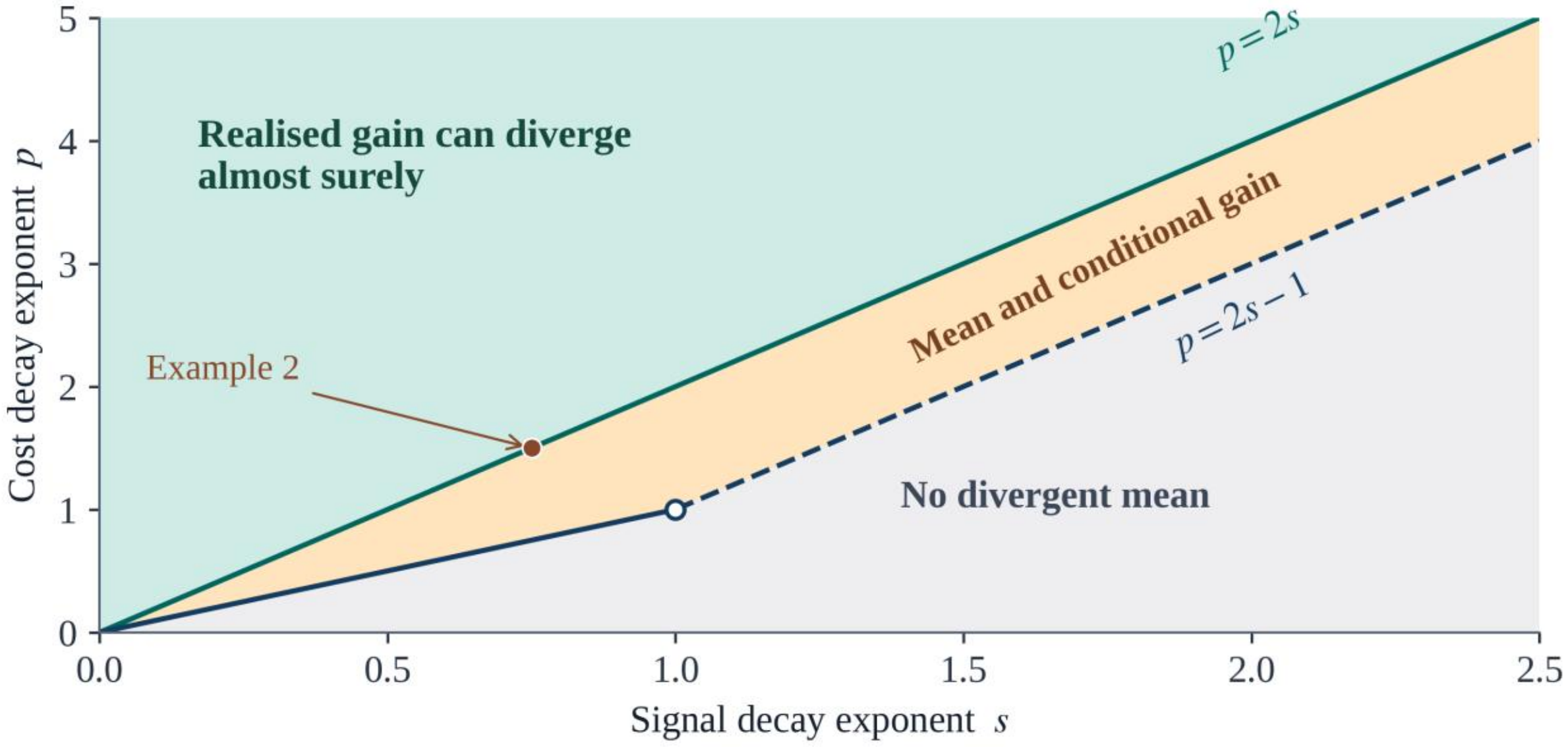

**Figure** 1. Unit stakes and zero activation charge. Mean and conditional gain are feasible for $p > s$ and $p \geq 2s - 1$. The dashed lower edge is included for $s > 1$. Realised gain requires $p > 2s$ strictly. The filled brown point is Example 2. Source is equation (22).

**Reuse.** A rising number of beneficiaries increases $g$ when one inference serves all of them. This can move the mean boundary. If each beneficiary also costs at least $\eta > 0$ to serve and contributes at most $v$ units of gain, every policy satisfies $S_n \leq (v/\eta) \sum_{i \leq n} C_i$. Free dissemination is therefore a consequential assumption.

# 7 What a thermal energy budget covers

## 7.1 An explicit sensor model

Consider the work of clearing a binary response register in a bath at $T_i > 0$. Its two locally equilibrated logical states have equal free energies. After each response, including the last, a local controller resets the decoupled register. It knows $X_i$. Only the noisy response reaches the agent. The reset controller cannot use a receiver’s copy, any spin carrying the new noise, a noise seed, a stopping decision or other records of the new noise. Each reset uses a fresh bath, returns the register Hamiltonian to its initial form and restores all auxiliaries jointly. The auxiliaries start uncorrelated with the new noise. Timing and work fluctuations reveal nothing to the agent.

Conditional on $X_i$ and the history before the probe, the response has crossover probability $q_i$. A reversible relabelling by $X_i$ leaves a Bernoulli noise bit. Restoring that bit to a blank state raises its nonequilibrium free energy by $k_{\mathrm{B}}T_iH(q_i)$ for locally equilibrated logical states. The isothermal work inequality bounds mean supplied work below by this increase.[15] Write the bound in joules as

$$\ell_i = k_{\mathrm{B}}T_iH(q_i), \qquad H(q) = -q\log q - (1-q)\log(1-q). \tag{23}$$

All logarithms are natural. To see the limiting cost, raise the energy of the less occupied state suddenly by $\Delta = k_{\mathrm{B}}T_i\log\big((1-q_i)/q_i\big)$. The new gap matches the initial occupations. Raise it further quasistatically to infinity, isolate the empty level and return it to its initial energy. The mean work is

$$q_i\Delta + k_{\mathrm{B}}T_i\log\Big(1 + \exp\big(-\Delta/(k_{\mathrm{B}}T_i)\big)\Big) = \ell_i. \tag{24}$$

This is an infimum for ideal control. Experiments with biased memories support the entropy dependence of the work. A finite-time device may require more.[16]

## 7.2 Charging for sequential observations

The decision to request probe $j$ precedes its noise. Conditional expectation for each requested probe, followed by summation, gives a mean reset charge of at least $\ell_i\mathbb{E}\tau_i$. More precisely the assertion holds first for each finite truncation, then for the sum of the nonnegative conditional mean charges. It does not bound each fluctuating work sample.

Set $c_i = u_i + \ell_i$ for a specified additional nonnegative charge $u_i$. This defines a deterministic accounting rule in mean-work units. A hard budget for this rule constrains the charged amount. It gives no hard cap on the stochastic heat released by an individual device.

[15] Sagawa and Ueda, “Minimal Energy Cost” (2009), on symmetric memories, and del Rio et al., “Thermodynamic Meaning” (2011), on conditional erasure.

[16] Gavrilov, Chétrite and Bechhoefer, “Direct Measurement” (2017), 11097–11102.

## 7.3 Transferring the tests to comparable charges

**Corollary 3.** Suppose a sensor supports all schedules, preserves the observation law and supplies no extra information. Let its deterministic activation and per-probe charges be uniformly comparable to $a_i$ and $u_i + \ell_i$, respectively. That is, common constants $0 < \alpha \leq \beta < \infty$ bound the actual charges below and above by these multiples, including zero charges. Then the three tests using the reference prices are exact for the actual charges.

**Proof.** On every transcript the total charge lies between $\alpha C$ and $\beta C$. Finite expected expenditure is equivalent for the two budgets. A construction with a hard cap remains feasible after dividing the target budget by $\beta$. With only a lower bound, failure of a test proves impossibility. Sufficiency requires a realisable upper bound.

For nonvanishing stakes and these comparable deterministic charges, R is equivalent to

$$\liminf_i \left( a_i + \frac{u_i + k_{\mathrm{B}} T_i H(q_i)}{(1-2q_i)^2} \right) = 0. \tag{25}$$

If bath temperatures are bounded away from zero and $q_i \geq q_0 > 0$, the reset term alone rules this out. As $q_i$ tends to one half, the output carries less information about the correct choice, while the entropy of the bit to be reset tends to $\log 2$.

## 7.4 A physical scale and its limits

At 300 K with $q = 0.4$, the reset benchmark is about $2.79 \times 10^{-21}$ J. Requiring a mean signed correctness of $1/2$ forces at least $0.25/d^2 = 6.25$ probes in expectation by (7), so the mean local reset cost is at least $1.74 \times 10^{-20}$ J. This illustrative lower bound excludes sensing, storage, transport and actuation.

If a copy of the output is available to the reset controller, reversible uncomputation can clear a duplicate. Work recovered during measurement may also offset reset work. Accounting for a complete cycle requires specifying the final state of every memory, the accessible correlations and the treatment of recovered work.[17]

A sequence $T_i \to 0$ could lower the reset charge in (25). Maintaining a cold reservoir, running a clock and waiting for a favourable task can each consume energy. Any strictly positive fixed charge for every arrival makes a finite total budget impossible on an infinite stream. The theorem prices selected tasks and treats waiting as free.

Dyson proposed indefinite activity from a finite energy store under specific scaling laws. Krauss and Starkman derived limits under different cosmological assumptions.[18] Whether a physical universe can supply the assumed sequence of tasks remains open.

---

[17] Boyd, Mandal and Crutchfield, “Thermodynamics of Modularity” (2018), and Sagawa and Ueda, “Minimal Energy Cost” (2009).

[18] Dyson, “Time without End” (1979), and Krauss and Starkman, “Life, the Universe, and Nothing” (2000).

# 8 Exact finite-budget comparisons

## 8.1 Reduction to integer thresholds

For a prefix of $N$ tasks let $V_N(B)$ be the supremum of the expected total score at expected cost at most $B > 0$. The symmetric sequential probability ratio test gives an explicit menu of policies. On task $i$, stop when the absolute sum of probe signs first equals $k$, then choose its sign. Write $k = 0$ for a skip.[19]

With $\theta_i = 1/2 \log\left((1 + d_i)/(1 - d_i)\right)$, a positive threshold has the following advantage, gain and expected charge.

$$r_{ik} = \tanh(k\theta_i), \quad G_{ik} = w_i r_{ik}, \quad D_{ik} = a_i + \frac{c_i k r_{ik}}{d_i}. \tag{26}$$

Set $G_{i0} = D_{i0} = 0$. Take $r_{i0} = 0$. The formulas are classical. The following argument also shows why conditioning on past outcomes cannot improve a linear price comparison.

**Proposition 1.** Given any policy with finite expected cost on the prefix, a mixture of threshold choices on each task earns at least as much in expectation at no greater expected cost.

**Proof.** Write $Z = \sum_{j \leq \tau_i} Y_{ij}$ and $K = |Z|$. At a stopped history the policy factors cancel in the likelihood ratio, leaving $\left((1 + d_i)/(1 - d_i)\right)^Z$. With a fair prior the posterior is $\tanh(\theta_i Z)$. No decision can exceed expected reward $w_i \mathbb{E} r_{iK}$ . Predictable sampling and conditional independence give

$$d_i \mathbb{E}\tau_i = \mathbb{E}[X_i Z] = \mathbb{E}[K r_{iK}]. \tag{27}$$

For the first equality, sum the expectations of $X_i Y_{ij}$ on $\{\tau_i \geq j\}$. Absolute integrability follows from the finite mean count. At any fixed positive threshold termination has a geometric tail in blocks of $2k$ probes, since a run of positive signs suffices and has positive conditional probability. Thus (27) also establishes (26) for a fixed threshold.

Now draw a threshold independently from the marginal law of $K$ for each task, using zero as a skip. The mixture attains the gain upper bound, matches the expected number of probes and pays activation with probability $\Pr(K > 0) \leq \Pr(\tau_i > 0)$. Adding over tasks proves the claim. The reduction concerns expectations. It need not preserve the distribution of realised energy or the order of outcomes.

[19] Wald and Wolfowitz, “Optimum Character” (1948), and Boyarskaya and Ipeirotis, “Adaptively Strong Majority Voting” (2024), theorems 1–2.

## 8.2 The energy required for a specified target

For a price $\lambda > 0$ per unit of energy, define the best net gain $J_i(\lambda)$ on task $i$. A finite calculation suffices.

$$J_i(\lambda) = \max_{k \geq 0}(G_{ik} - \lambda D_{ik}), \qquad k \geq \frac{w_i d_i}{\lambda c_i} \Rightarrow G_{ik} - \lambda D_{ik} \leq 0. \tag{28}$$

**Proposition 2.** The finite expected-budget frontier satisfies

$$V_N(B) = \inf_{\lambda > 0}\{\lambda B + \sum_{i=1}^{N} J_i(\lambda)\}. \tag{29}$$

**Proof.** Proposition 1 and summation give the upper bound. Randomisation makes the supremal value nondecreasing and concave in $B$. It is finite and has a supporting slope at each interior budget. The limit as $B$ increases is $\sum_{i \leq N} w_i$ by (26). At any finite budget the expected count on the first task is at most $B/c_1$. Since $K \leq \tau_1$, Markov’s inequality puts probability at least one half on $K \leq \lceil 2B/c_1 \rceil$, where the advantage is strictly below one. Thus the limit has not been reached and every supporting slope is positive.

For such a slope $\lambda$, the support inequality bounds the gain minus $\lambda$ times cost of every policy by $V_N(B) - \lambda B$. Independently maximising (28) attains the sum of the net gains, proving the reverse inequality. Attainment at the budget also follows by mixing maximisers. In a neighbourhood of this positive price only finitely many choices can be active. At a minimum of the piecewise linear dual their combined charges bracket $B$, so a mixture of two maximising schedules suffices.

**Energy frontier.** For target $G > 0$ the least expected charge, allowing any finite prefix, is

$$E_*(G) = \inf_{N \geq 1} \inf\{B > 0 : V_N(B) \geq G\}. \tag{30}$$

Under M this infimum is zero for every finite target. A sufficiently long prefix of an arbitrarily low expected-cost policy reaches the target in expectation. When M fails, (10) implies $E_*(G) \geq (G - H)_+/(L + 1)$ for some finite $H = \sum_{h_i > L f_i} h_i$. If the target is unattainable, the infimum is infinite. A zero infimum permits arbitrarily long waiting and need not be attained at zero cost.

**An exact thermal example.** Return to Section 7.4 with $q = 0.4$, zero activation cost and target mean signed correctness $1/2$. By (26) the mean count at threshold advantage $r$ lies on the curve $r \operatorname{arctanh}(r)/(d\theta)$. Its second derivative is $2/(d\theta(1 - r^2)^2) > 0$. Thus adjacent thresholds form the lower convex hull, including the skip at the origin. By Proposition 1 it suffices to mix thresholds 2 and 3, with advantages $5/13$ and $19/35$. Probabilities $13/48$ and $35/48$, respectively, yield the minimum mean count $335/48$. The corresponding ideal mean reset work is $1.95 \times 10^{-20}$ J.

## 8.3 A reproducible three-task calculation

Consider the following constructed instance. Prices are illustrative joule charges. They do not represent a hardware measurement.

**Table** 2. Task parameters for the finite comparison.

| Task | Stake $w_i$ | Signal $d_i$ | Activation $a_i$ (J) | Probe $c_i$ (J) |
| --- | ---: | ---: | ---: | ---: |
| A | 1 | 0.60 | 0.25 | 0.25 |
| B | 2 | 0.40 | 0.30 | 0.20 |
| C | 4 | 0.20 | 0.40 | 0.10 |

Compare sequential stopping with a policy that commits to a sample count before seeing the current task’s responses. Randomised counts and dependence on completed tasks are allowed. In a fixed batch, majority voting maximises expected gain. A positive even count has the same accuracy as the previous odd count under fair tie-breaking and costs more. For odd $n$ use

$$F_n(d) = 2 \sum_{j=(n+1)/2}^{n} \binom{n}{j} P^j (1 - P)^{n-j} - 1, \qquad P = (1 + d)/2. \tag{31}$$

The batch price search keeps zero and odd counts below $w_i/(\lambda c_i)$. For both methods we form the upper concave hull of the attainable cost and gain pairs. Enumerating at prices down to $0.05$ suffices for the displayed range. At that price the optimising schedules for both curves spend more than 10 J.

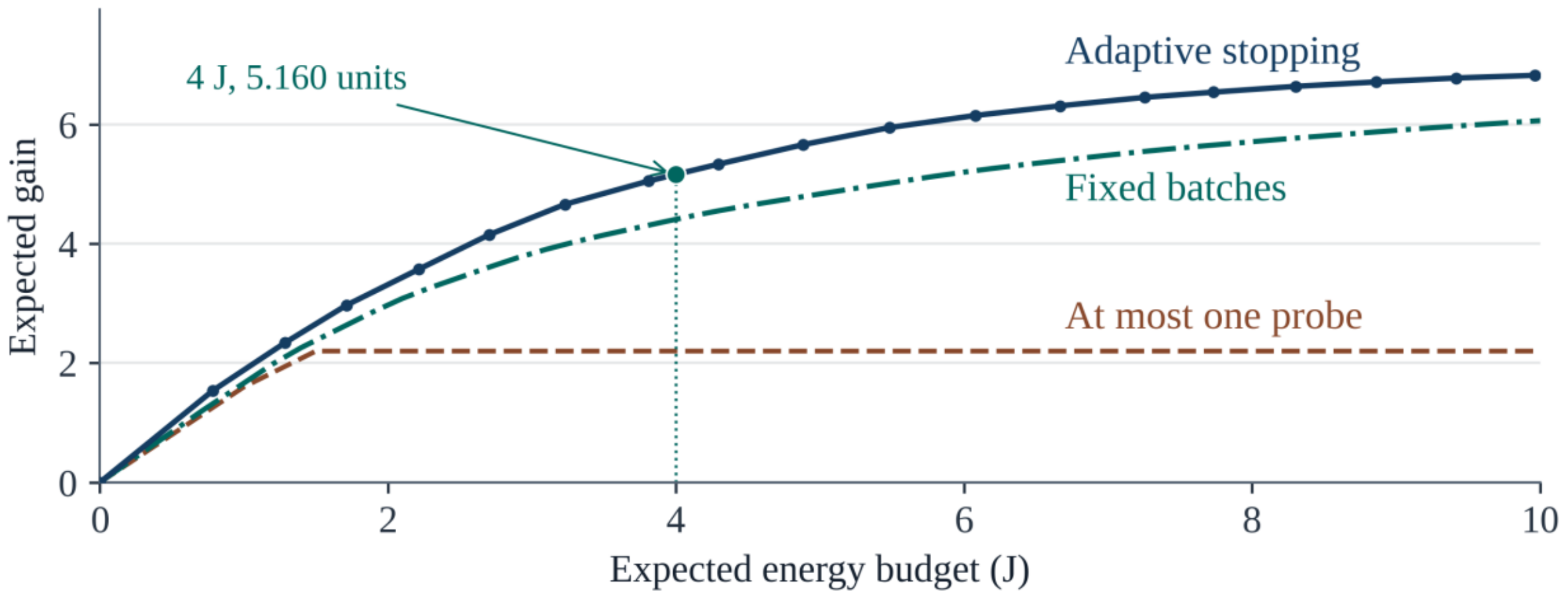

**Figure** 2. Exact frontiers for Table 2, with linear interpolation by randomisation. The green marker identifies the adaptive optimum at 4 J. The one-probe policy exhausts its useful options at 1.5 J.

At 4 J, adaptive stopping yields 5.160205 units, compared with 4.407566 for optimal fixed batches, a 17.08% increase. This is a constructed comparison at equal expected expenditure. Individual stopping times may exceed their means.

# 9 When opportunities arrive unpredictably

## 9.1 What an online policy can use

Let $\mathcal{D} = \left((a_i, c_i, d_i, w_i)\right)_{i \geq 1}$ have a known law with arbitrary dependence across entries. Each satisfies Section 3 with $\mathbb{E}w_i < \infty$ and is revealed on arrival. The profile, independent fair signs, independent uniforms generating probe errors and policy seed are mutually independent.

**Theorem 2.** M holds exactly when the first series in Table 1 has infinite expectation for every integer $L \geq 1$. P and R each hold exactly when the corresponding series diverges for every such $L$ for almost every profile. A policy using only entries revealed so far can achieve M under any positive expected budget, or P or R under any positive hard cap, whenever its condition holds.

**Proof.** The controller’s posterior is unchanged by conditioning on the full profile. For a finite stopped transcript, condition on $\mathcal{D}$ and compare $X_i = +1$ with $X_i = -1$. The fair prior, previous history and independent policy randomness give equal factors. Sampling, stopping and action probabilities given that transcript also cancel. The likelihood ratio is $\prod_{j \leq \tau_i} \left[(1 + d_i Y_{ij})/(1 - d_i Y_{ij})\right]$, with empty product one. This ratio uses only $\mathcal{F}_i$ since $d_i$ is revealed. Hence $\mathbb{E}[X_i \mid \mathcal{F}_i, \mathcal{D}]$ is $\mathcal{F}_i$-measurable and equals $M_i$ by the tower property.

Theorem 1 applies for almost every fixed profile. Integrating (10) proves necessity for M. For P and R the conditional probability of success with finite expenditure vanishes on almost every profile that fails the relevant test. The filters are nested, so integer thresholds suffice.

**Mean gain.** For each $\lambda_j$ of Section 5.3, take a deterministic finite window after all previous windows whose expected eligible mass $H_j$ is at least $\lambda_j$. Such a window exists by monotone convergence and $h_i \leq w_i$. With independent probability $\lambda_j/H_j$ use (11) on all eligible arrivals in that window. Integrating (12) gives gain at least $1/12$ and cost at most $1/(8\lambda_j)$ in expectation. The controller needs the law only to plan the windows and their probabilities.

**Conditional and realised gains.** For P, close each block as soon as its required mass arrives. For R, give half the budget to the large stakes and half to the small ones. At the $j$th large selection take the first $w_i \geq 1$ satisfying $2f_i + 2(j + 1)\log(2)b_i \leq B2^{-j-1}$. In parallel, form blocks with the R filter on $w_i < 1$. Even partial blocks respect their allocated budgets. Conditional on the profile these schedules fix the probe counts, so rewards on the chosen tasks are independent.

If large selections continue forever, their score tends to infinity by the summable error bound. If they stop, the large score stabilises. The small score converges when its total mean is finite by the variance bound, and tends to infinity otherwise by (19). If a large selection never completes, a sufficiently restrictive R filter excludes all subsequent large tasks. By nesting, each remaining small block must then fill on every passing profile. This gives R. The block proof of Section 5.4 gives P.

## 9.2 The probability of success when only some profiles qualify

For $G \in \{\mathrm{P}, \mathrm{R}\}$ let $\Omega_G$ be the event that the corresponding series diverges at every positive integer threshold. This event depends only on the environmental profile. For policy $\pi$, let $E_{\mathrm{P}}$ denote $A_n \to +\infty$ and $E_{\mathrm{R}}$ denote $S_n \to +\infty$. Write $C$ for its lifetime charge.

**Exact success probability.** For either goal separately and every deterministic cap $B > 0$,

$$\max_{\pi:\, C \le B} \Pr_{\pi}(E_G) = \max_{\pi} \Pr_{\pi}(E_G \cap \{C < \infty\}) = \Pr(\Omega_G). \tag{32}$$

The first maximum ranges over policies that respect the cap on every path. The second allows an unrestricted policy but counts only successes with finite expenditure. The same maximum holds under $\mathbb{E}C \le B$, since a hard cap implies the expected cap and finite expectation implies finite expenditure almost surely. In all three cases, profile entries are revealed on arrival.

**Proof.** Any policy in the first maximum spends finitely, so the first maximum cannot exceed the second. Conditional on a failing profile, the pathwise converse rules out joint success and finite cost, up to a null set of profiles. On a passing profile the conditional probability is at most one. Integrating gives the upper bound $\Pr(\Omega_G)$.

For the reverse inequality use the corresponding online rule in Section 9.1. Select block scales $\lambda_j = 2^j \lambda_0$ with $\lambda_0 \ge \max(1, 4/B)$ for $j \ge 1$. The cap holds even if a block never closes. The policy never tests membership in $\Omega_G$. Its conditional probability of success is one on almost every passing profile. Integrating proves attainment by the same policy across profiles.

If $\Pr(\Omega_G) = 1$, the goal is attainable almost surely. When $0 < \Pr(\Omega_G) < 1$, no policy can guarantee the goal almost surely, yet the same cap permits success on a set of positive probability. Only $\Pr(\Omega_G) = 0$ rules out all such successes.

**A probability strictly between zero and one.** A fair coin fixes a regime for all tasks $i \ge 2$. In both regimes $a_i = 0$, $w_i = 1$ and $d_i = 1/2$. The probe price is $i^{-2}$ in one regime and one in the other. After a long enough prefix, buy a single probe whenever the price is below one. The remaining cost is at most $B$. In the cheap regime the conditional gain is $1/2$ each time and the strong law gives realised divergence. In the expensive regime a finite budget buys only finitely many probes. Each maximum in (32) is therefore $1/2$.

**Why M differs.** Instead draw $K$ with $\Pr(K \ge i) = 1/i$. Offer the cheap price only through $K$. The same rule earns $1/(2i)$ in expectation at every sufficiently late index, so M holds. Yet $K$ is finite almost surely. The success probability is zero for both pathwise goals. A divergent expectation alone need not imply success on any set of positive probability.

# 10 Information and realised gain

## 10.1 How much information must the controller acquire?

Let $D(m) = \ell(m, m)$ from (16), the relative entropy in nats of a sign of mean $m$ against a fair sign. Then $\mathbb{E}D(M_i)$ is the mutual information between $X_i$ and the pre-outcome history. Since $D(0) = D'(0) = 0$ and $D''(m) = 1/(1 - m^2) \geq 1$, (7) and (16) imply

$$\frac{m^2}{2} \leq D(m) \leq m^2, \qquad \mathbb{E}D(M_i) \leq \mathbb{E}[d_i^2 \tau_i]. \tag{33}$$

Indeed, $\mathbb{E}[D(M_i) \mid \mathcal{D}] \leq d_i^2 \mathbb{E}[\tau_i \mid \mathcal{D}]$ by the posterior identity in Section 9.1. Integration keeps the random $d_i^2$ inside the expectation because the controller can use reliability when choosing the count. For a given $d_i$, a first probe carries $D(d_i) = \log 2 - H(q_i)$ nats and costs between $b_i$ and $2b_i$ per nat excluding the activation charge.

**Proposition 3.** On the event $S_n \to +\infty$, the series $\sum_i D(M_i)$ diverges almost surely, even without an energy constraint.

**Proof.** Stop counting rewards just before cumulative $D(M_i)$ first exceeds an integer $J > 0$. The decision is measurable before the outcome. For retained actions the sum of squared biases is at most $2J$ by (33). The oversized-action and logarithm arguments of Sections 5.5–5.6 with $I$ empty exclude divergence of the stopped score. Take the union over $J$. For random profiles condition first on $\mathcal{D}$. The argument also covers correlated probes with the true commitment posterior.

## 10.2 Finite information can coexist with an oscillating score

If $\sum_i \mathbb{E} D(M_i) < \infty$, then $\sum_i D(M_i) < \infty$ almost surely by nonnegativity. This rules out sustained growth to positive infinity. The score itself can still visit arbitrarily large positive and negative levels.

In the second example of Section 1, follow one probe per call. Then $|M_i| = 1/i$ and the total information is at most $\sum_{i \geq 2} i^{-2}$. The independent rewards are signs of mean $1/i$. Relative to a fair random walk with law $Q$, their likelihood ratio through $n$ satisfies

$$L_n = \prod_{i=2}^{n} (1 + R_i/i), \qquad \mathbb{E}_Q L_n^2 = \prod_{i=2}^{n} (1 + i^{-2}) \leq K < \infty. \tag{34}$$

For the event $A$ of avoiding a fixed integer level through $n$, Cauchy–Schwarz gives $\Pr(A) \leq \sqrt{KQ(A)}$. A fair walk hits every positive level $k$ almost surely since its chance of hitting $k$ before $-m$ is $m/(m + k)$, tending to one. Reflection handles negative levels. Thus $Q(A) \to 0$. Intersecting the resulting probability-one events over all integer levels proves $\limsup S_n = +\infty$ and $\liminf S_n = -\infty$ almost surely.

# 11 A Boltzmann sensor with paid updates

## 11.1 Where the information enters

In this model a sensor stays coupled to the hidden sign during each paid update. This assumption is essential. Running a sampler inside a controller on a fixed record cannot, by itself, supply further evidence about the world. Here the environment fixes a spin $X = x$. A second visible spin $Y$ supplies the readout and a hidden spin $H$ mediates the interaction. Only $Y$ is readable by the learner. Suppress the task index for now.

The restricted Boltzmann machine (RBM) has no within-layer edges. For positive dimensionless couplings $J, K$ its conditional equilibrium law is

$$\pi_x(h, y) = \frac{\exp(Jxh + Khy)}{4 \cosh J \cosh K}, \qquad h, y \in \{-1, 1\}. \tag{35}$$

A task starts with a public, independent fair $Y_0$. The first sweep costs $a + c$ and each later sweep costs $c$. Each sweep first samples $H$ with mean $\tanh(Jx + KY_{t-1})$, then samples $Y_t$ with mean $H \tanh K$, using fresh random draws. The controller sees each $Y_t$ and may stop adaptively. It receives no information from the timing, the hidden update or the device’s energy fluctuations. Between paid sweeps the sensor remains fixed. A new task has a new independent state and initialisation.

**Lemma 3.** Put $u = \tanh J$, $v = \tanh K$. The equilibrium alignment $d$ and the nontrivial transition eigenvalue $1 - \gamma$ satisfy

$$d = uv, \qquad \gamma = \frac{1 - v^2}{1 - d^2}, \qquad P_x(s, y) = (1 - \gamma)\mathbf{1}_{\{y = s\}} + \gamma \frac{1 + dxy}{2}. \tag{36}$$

**Proof.** Summing over $h$ gives the equilibrium mean $dx$. Given the previous sign $s$, the next mean is $v \tanh(Jx + Ks) = v(ux + vs)/(1 + uvxs)$. Multiplication by $1 - uvxs$ in numerator and denominator gives $(1 - \gamma)s + \gamma dx$. A binary law is determined by its mean. The kernel preserves the equilibrium marginal and multiplies centred signs by $1 - \gamma$ in conditional expectation.

For any $0 < d, \gamma < 1$, take $v = \sqrt{1 - \gamma(1 - d^2)}$ and $u = d/v$. Both are strictly between zero and one. Thus mixing can vary while equilibrium accuracy stays fixed. The boundary $\gamma = 1$ represents the independent channel, obtained as a kernel limit. We use the kernel directly there.

**Posterior update.** Start at $m = 0$. Given the preceding sign $s$ and current posterior mean $m$, the predictive probability of a new sign $y$ is $\gamma(1 + dmy)/2$ if $y \neq s$ and $(2 - \gamma + \gamma dmy)/2$ if $y = s$. These follow by averaging (36) over the current posterior. Set $b = d$ on a change and $b = \gamma d/(2 - \gamma)$ on a repeat. Bayes’ rule gives $m' = (m + by)/(1 + bmy)$. Even a repeat carries information. For known task parameters after activation, $m$ and the last sign, together with the remaining budget and task index, suffice for within-task control.

## 11.2 Exact lifetime tests for correlated observations

After $n$ sweeps, following the last sign gives signed advantage $d[1-(1-\gamma)^n]$ by iterating the conditional mean. The entire sequence can carry more information. The tests below allow use of that entire record.

Restore task indices. Retain the first-sweep price $f_i = a_i + c_i$. Define the price of a mean refresh interval $r_i$, its price including activation $F_i$, and the cost scale $B_i$ for a reliable decision. Here $B_i$ is a price, distinct from a total budget $B$.

$$r_i = \frac{c_i}{\gamma_i}, \quad F_i = a_i + r_i, \quad B_i = \frac{r_i}{d_i^2}, \quad H_i = \min(w_i, w_i^2/B_i), \quad Z_i = \min(1, H_i). \tag{37}$$

**Theorem 3.** Under the initialisation and observation rules of Section 11.1, each goal holds exactly when its series in Table 3 diverges for every $L \geq 1$. Parameters are fixed and known. The expected budget in M and the hard budgets in P and R can each be arbitrarily small and positive. On any fixed profile failing the P or R test, the corresponding divergence with finite expenditure has probability zero.

**Table** 3. The common condition $H_i > LF_i$ applies to every row. Sum over indices meeting all conditions.

| Goal | Eligible indices | Required sum |
| --- | --- | --- |
| M Mean | $H_i > LF_i$ | $\sum H_i = \infty$ |
| P Conditional | $H_i > LF_i$ and $f_i < 1/L$ | $\sum Z_i = \infty$ |
| R Realised | $H_i > LF_i$ and $\max(F_i, B_i) < 1/L$ | $\sum Z_i = \infty$ |

The symbols $H_i, Z_i$ in this section refer to (37). With $\gamma_i = 1$, $F_i = f_i$ and Table 3 reduces to Table 1. In general the inequalities $H_i > LF_i$ and $f_i < 1/L$ do not imply $F_i < 1/L$. Conditional gain can exploit very small amounts of information before the sensor has mixed.

## 11.3 Necessity against adaptive stopping

For one task, represent each transition by an independent coin of success probability $\gamma$. On success draw a fresh sign of mean $dX$, otherwise copy the last sign. This representation follows from (36). The coin is hidden. Let $N$ count successes through the stopping time $\tau$. Give an analyst the coins as well as the agent’s observations, and denote the enlarged posterior mean by $\widetilde{M}$. The request for each sweep precedes its coin. Thus $\mathbb{E}N = \gamma\mathbb{E}\tau$ by summing over requested sweeps. This identity does not require independence of $N$ and $\tau$.

A copy leaves the enlarged posterior unchanged. On a refresh the conditional mean-square increment is at most $d^2$ by (6). Truncation as in Section 5.1 and projection onto the controller’s observations give the bound used below.

## 11.4 From information bounds to feasible policies

Write $K_* = \mathbb{E}C_i$ and $p_* = \Pr(N > 0)$. On $N = 0$ the enlarged posterior stays zero because $Y_0$ is independent of $X$. As $p_* \leq \Pr(\tau > 0)$ and $p_* \leq \mathbb{E}N$, we have

$$F_i p_* \leq K_*, \qquad \mathbb{E}M_i^2 \leq \mathbb{E}\widetilde{M}^2 \leq \gamma_i d_i^2 \mathbb{E}\tau_i = c_i \mathbb{E}\tau_i / B_i \leq K_*/B_i. \tag{38}$$

Conditional Jensen and Cauchy–Schwarz applied to the enlarged posterior yield

$$g_i = w_i \mathbb{E}|M_i| \leq w_i p_*, \qquad g_i^2 \leq w_i^2 p_* K_*/B_i. \tag{39}$$

Consequently Lemma 1 and (10) hold with $H_i, F_i, B_i$ replacing $h_i, f_i, b_i$ and with $p_*$ replacing activation probability. This proves M necessity. If the P sum is finite for some $L$, restrict (10) to $f_i < 1/L$. Summability of capped terms implies summability before capping. The remaining tasks each cost at least $1/L$ to enter. This proves P necessity.

If R fails, put $I = \{i: F_i < 1/L,\ B_i < 1/L\}$ for the failed threshold. On $I$, (10) bounds total absolute conditional gains in expectation. Outside $I$, either $B_i \geq 1/(2L)$ or $a_i \geq 1/(2L)$, since $F_i \leq a_i + B_i$. Bound $\mathbb{E}M_i^2$ by $2L\mathbb{E}C_i$ using (38) or the activation probability. This recovers (14), so the oversized-action, logarithm and localisation arguments apply unchanged.

## 11.5 Extracting evidence without observing refreshes

Set $\ell = \lceil 1/\gamma \rceil$ and observe the endpoints $T_j = Y_{j\ell}$, paying for all sweeps. Over one interval the refresh probability is $q = 1 - (1 - \gamma)^\ell \geq 1 - e^{-1}$. Using fresh private coins, form a sign $V_j$ whose conditional mean given the endpoints is

$$\frac{T_j - (1-q)T_{j-1}}{2-q}. \tag{40}$$

The numerator has absolute value at most $2 - q$, so the expression lies in $[-1,1]$. Conditional on $X$ and the preceding history, its expectation is $qdX/(2 - q)$. Thus the signs are independent given $X$, with signal at least $d/3$. For odd $m$, their majority has advantage at least $\min(1, d\sqrt{m})/9$ by Lemma 2. The maximum a posteriori (MAP) decision using all $\ell m$ paid observations does at least as well in expectation. This comparison device requires no access to the refresh coins.

To implement the comparison, call (40) $e_j$ and set $V_j = 1$ with probability $(1 + e_j)/2$. For fixed $X$ the conditional probability of that outcome, averaged over the next interval, is independent of all preceding intervals and auxiliary draws. Successive conditioning gives the product law. Furthermore $\ell \leq 2/\gamma$, so each such independent sign consumes at most two mean refresh intervals. The controller can use MAP directly and avoid the auxiliary draws.

## 11.6 Achieving mean and conditional divergence

Use $\lambda \geq 1$ and $L = 128\lambda^2$. On eligible tasks set $t = H$ for M or $t = Z$ for P, with task indices suppressed. Let $x = t/(4\lambda w)$. In both cases $0 < x \leq 1$, $f < t/L$ and $\rho = wd/r > \sqrt{L}$. The last inequality follows from $w^2d^2/r \geq H > LF \geq Lr$. For P when $H \geq 1$, the extra entry condition gives $f < t/L$.

**Short observations.** If $x \leq d$, take $n = \lceil x/(\gamma d) \rceil$ sweeps. The cost is at most $f + t/(4\lambda\rho)$. Let $E$ denote no visible change in the $n$ sweeps. Given $Y_0$, its probability is the average of $(1 - \gamma/2 + \gamma d/2)^n$ and $(1 - \gamma/2 - \gamma d/2)^n$. By convexity it is at least $(1 - \gamma/2)^n \geq 1/4$, using $n \leq 1/\gamma + 1$ and $1 - \gamma/2 \geq 2^{-\gamma}$. On $E$ the likelihood ratio gives

$$|M| = \tanh\left(n \operatorname{arctanh} \frac{\gamma d}{2-\gamma}\right) \geq \tanh(x/2) \geq x/4. \tag{41}$$

The final bound follows from concavity on $[0,1/2]$. Put $Q = wx\mathbf{1}_E/4$. It is a lower bound for the conditional MAP gain $w|M|$. Even a record of unchanged signs is evidence because the two possible states give different probabilities of persistence.

**Long observations.** If $x > d$, use $n = \ell m$ where $m$ is the least odd integer at least $(x/d)^2$. Then $m \leq 3(x/d)^2$ and $\ell \leq 2/\gamma$. Cost is at most $a + 6B_ix^2$. Set $Q = w|M|$. By Section 11.5, $\mathbb{E}Q \geq wx/9$. Equation (38) gives $\mathbb{E}Q^2 \leq 6w^2x^2$.

Both constructions, using $B_it \leq w^2$, satisfy

$$C_i \leq \frac{t}{2\lambda^2}, \qquad \mathbb{E}Q \geq \frac{t}{64\lambda}, \qquad \mathbb{E}Q^2 \leq 6w^2x^2. \tag{42}$$

For the short case, substitute $\rho > \sqrt{128}\lambda$ into the cost estimate. The event $E$ has probability at least $1/4$, so $\mathbb{E}Q \geq wx/16$ and $Q^2 \leq w^2x^2/16$. For the long case use $a \leq f < t/L$ and $6B_ix^2 \leq 3t/(8\lambda^2)$. The factor $1/2$ in the charge bound accommodates both roundings.

Form the increasing blocks of Section 5.3. For M, playing a block of mass $D$ with probability $\lambda/D$ yields at least $1/64$ expected gain for at most $1/(2\lambda)$ expected cost. For P, always play. Block mass is at most $\lambda + 1$, cost at most $1/\lambda$ and variance of the independent proxy sum at most $3/(4\lambda)$. Summability of these variances and the positive block means give P as in Section 5.4.

## 11.7 Achieving realised divergence

**Large stakes.** If arbitrarily large $L$ admit eligible $w_i \geq 1$, select increasing such tasks. On selection $j$ sample the least odd $m$ at least $18(j+1)\log(2)/d_i^2$ intervals of length $\ell$. The independent comparison in Section 11.5 and Hoeffding’s bound give MAP error at most $2^{-j-1}$. The charge is at most $4F_i + 36(j+1)\log(2)B_i$. Choose the task so this is at most $B2^{-j}$. Summable errors imply eventual correctness almost surely. Every correct choice gains at least one.

**Small stakes.** Otherwise all eligible tasks have $w_i < 1$ at sufficiently large thresholds. Use the P blocks with R eligibility, $t = Z_i = H_i$ and $y = \max(x, w_i)$. Always take full intervals, using the least odd $m \geq (y/d_i)^2$. Since $m \leq (y/d_i)^2 + 2$,

$$C_i \leq 4F_i + 2B_i x^2 + 2B_i w_i^2 \leq t/\lambda^2. \tag{43}$$

Indeed $F_i < t/L$ and $B_i x^2 \leq t/(16\lambda^2)$. If $t = w_i$, then $B_i w_i^2 \leq t/L$. If $t = w_i^2/B_i$, then $B_i w_i^2 = B_i^2 t \leq t/L$. The charge per block is at most $2/\lambda$. Its mean gain is at least $1/36$ since the expected gain on each task exceeds or equals $w_i y/9 \geq t/(36\lambda)$. This gain is also at least $w_i^2/9$. Hence the argument of (19) applies with 9 replacing 3. Choosing the initial block scale sufficiently large meets any positive budget. This completes Theorem 3.

**Corollary 4.** If $\inf_i w_i > 0$, R holds if and only if

$$\liminf_{i \to \infty} \left( a_i + \frac{c_i}{\gamma_i d_i^2} \right) = 0. \tag{44}$$

**Proof.** Along a subsequence making the expression tend to zero, $F_i \leq a_i + B_i$ tends to zero and $Z_i$ stays bounded below. Every R sum diverges. Conversely, R supplies infinitely many indices with $F_i$ and $B_i$ simultaneously below each positive cutoff. As $a_i \leq F_i$, the limit inferior is zero.

**A finite price for reliability.** Let $K_i(1/2)$ be the infimum expected cost to achieve $\mathbb{E}[U_i X_i] \geq 1/2$ on a fresh task. Then $a_i/2 + B_i/4 \leq K_i(1/2) \leq a_i + (4 + 36\log 4)B_i$. For the lower bound, activation has probability at least one half. By Cauchy–Schwarz, $\mathbb{E}M_i^2 \geq 1/4$, so (38) forces probe expenditure at least $B_i/4$ in expectation. For the upper bound use the large-stake construction at $j = 1$. Its error is at most one quarter. The count costs at most $(4 + 36\log 4)B_i$ before activation, since $c_i/\gamma_i \leq B_i$. Thus the expression in (44) measures a decision cost up to universal constants.

**Initialisation matters.** The reliability scale in (44) assumes no uncharged transition, including during a long wait. Equilibrium initialisation changes this conclusion. For $w_i = 1$, $a_i = 0$, $d_i = 1/2$ and $c_i = \gamma_i = i^{-2}$, even one equilibrium draw per task at price $c_i$ would suffice by the strong law. An independent initial sign excludes that shortcut. In particular, waiting to select a favourable task does not bring its sensor closer to equilibrium.

# 12 What changes when mixing slows?

## 12.1 Equal equilibrium accuracy, opposite outcomes

**Theorem 4.** There are two families of RBM sensors with identical equilibrium accuracy, activation prices, sweep prices and stakes such that one permits R under every positive budget and the other precludes even M.

**Proof.** For $i \geq 2$, take $w_i = 1$, $a_i = 0$, $d_i = 1/2$ and $c_i = i^{-2}$. Set $\gamma_i = 1/2$ for the first family and $\gamma_i = i^{-2}$ for the second. Lemma 3 supplies finite couplings at every index. Both sensors have equilibrium accuracy $3/4$. Their first-sweep accuracies are $5/8$ and $1/2 + 1/(4i^2)$, respectively. In the first family, one paid sweep per task yields independent signed gains of mean $1/4$. Skip a sufficiently long prefix to satisfy the budget. The strong law gives R.

For the second family, $F_i = 1$ and $B_i = 4$. More directly, the expected absolute conditional gain is at most the probability of any refresh, hence at most $\gamma_i \mathbb{E}\tau_i = \mathbb{E}C_i$. Summing excludes M for every policy of finite expected cost. Theorem 3 also excludes P and R, including positive-probability success at finite spend.

**Scope of the construction.** The equal prices are stipulated charges. Section 12.5 proves that neither family can sustain these prices indefinitely if the bill must cover local reset at fixed positive temperature. The separation concerns the observation laws under the stated prices.

**Why entry matters.** Keep the slow family but set $w_i = i^2$. A single sweep with no visible change gives conditional MAP gain $w_i \gamma_i d_i/(2 - \gamma_i) \geq 1/4$. A change gives $w_i d_i$. Thus P holds under any positive budget after skipping a prefix, even though $F_i = 1$. Since $B_i = 4$, R still fails. This example rules out replacing the entry filter in P by a full refresh price.

## 12.2 Random profiles with a changing sensor

**Corollary 5.** Theorem 2 and the maximum probabilities in (32) hold with Table 3 in place of Table 1 if $\gamma_i$ is included in the exogenous profile and revealed on arrival.

**Proof.** In a stopped record the policy factors cancel in the likelihood ratio. The remaining factors in (36) use only revealed entries, preserving the posterior as in Section 9. Integrate the analogue of (10) for M necessity. Use windows of expected $H_i$ mass with (42) for sufficiency. For P, apply (42) to blocks of eligible $Z_i$ mass. For R, use the two schedules of Section 11.7 with separate counters and half the budget each.

Use the scales of Section 9.2 and $L_j = 128\lambda_j^2$. Each block, complete or incomplete, costs at most $1/\lambda_j$ for P and $2/\lambda_j$ for small stakes under R. For the $j$th selection among $w_i \geq 1$, require $4F_i + 36(j + 1)\log(2)B_i \leq B2^{-j-1}$. If this selection never occurs, all later large stakes fail a sufficiently restrictive R filter. The remaining blocks fill on passing profiles. If large selections continue, the small score converges or tends to infinity by the variance bound. The fixed-profile converse and the same integration as in (32) give the claimed maxima.

## 12.3 How much can reuse offset slow mixing?

An inference can cover several beneficiaries when a common hidden state determines the right intervention. Model $m_i$ simultaneous sites of individual value $v_i$ by the single stake $w_i = m_i v_i$. Include any distribution or deployment charge in $a_i$. Sharing a measured signal in this way is distinct from learning an unknown parameter across independent tasks.

**Corollary 6.** Take the powers in (21), now with $\gamma_i \asymp i^{-t}$, $t \geq 0$. Write $u = \min(r, p)$, $v = \min(r, p - t)$ and $m = \min(g, 2g + p - t - 2s)$. Here $g$ includes any growth in the number of beneficiaries. Under the RBM kernel,

$$
\begin{array}{ccc}
\mathrm{M} & \Leftrightarrow & (m \geq -1) \wedge (m + v > 0), \\
\mathrm{P} & \Leftrightarrow & \mathrm{M} \wedge (u > 0), \\
\mathrm{R} & \Leftrightarrow & \mathrm{P} \wedge (p > t + 2s).
\end{array}
\tag{45}
$$

**Proof.** Now $f_i \asymp i^{-u}$, $F_i \asymp i^{-v}$, $B_i \asymp i^{t+2s-p}$ and $H_i \asymp i^m$. The efficiency ratio grows unboundedly exactly when $m + v > 0$. At equality its upper bound excludes some large threshold. For eligible tails the sum diverges exactly when $m \geq -1$. The P entry filter requires $u > 0$. For R the reliability filter adds $p > t + 2s$, which together with $u > 0$ also implies $v > 0$.

**A sharp reuse threshold.** Let $a_i = 0$, $d_i = 1/2$, $\gamma_i = 1/i$, $c_i = i^{-3/2}$ and $v_i = 1/i$. Serve $\lceil i^\kappa \rceil$ sites per task, $0 \leq \kappa \leq 1$. Here $v = 1/2$ and $m = \min(\kappa - 1, 2\kappa - 3/2)$. The three goals hold exactly when $\kappa > 1/2$. At equality the eligible mass test fails through a bounded efficiency ratio. For $p \leq t + 2s$ even increasing the stake cannot make R feasible. For the bounded site values here, a positive cost floor per site also blocks divergence by Section 6.3.

The threshold assumes that a single action earns the combined signed reward and that outcomes are revealed only after commitment. With independent signs the controller cannot transmit its knowledge of one sign to the other sites. With sequential label revelation for a common state it might instead exploit a free label. Experiment 5 compares simultaneous interventions, keeping the observation budget fixed.

For intuition at the boundary $\kappa = 1/2$, each group is worth about $i^{-1/2}$ and the same order of expenditure buys one mean refresh interval. Combining more and more such groups cannot make their gain per unit charge arbitrarily large. Increasing $\kappa$ raises the aggregate stake while leaving both the spectral gap and the price unchanged. This produces the threshold without any improvement in the individual sensor.

## 12.4 Information and work along a Gibbs trajectory

With a random profile, (38) and the posterior entropy bound give

$$\mathbb{E}D(M_i) \leq \mathbb{E}[\gamma_i d_i^2 \tau_i]. \tag{46}$$

This is information about the task sign, measured in nats. The parameter $\gamma_i$ describes the conditional transition law. It ignores the engineering cost of generating a transition. Even a mathematically equivalent sampler can have different operation counts.

**Proposition 4.** Condition on the full profile. Use a decoupled symmetric output register, distinct from the coupled spin. Reset it after every requested sweep, including the terminal sweep, under Section 7. A decision to stop, the timing, any work charge and the remaining balance must reveal no fresh output to the reset controller and no extra information to the learner. The reset controller may use $X$ and the previous readout but cannot access the new retained copy, the updated hidden spin, the random draw or any other record of the fresh output. For $s = XY_{j-1}$ define $p_s = \gamma(1 - ds)/2$. Let $W_{\mathrm{out}}$ denote the expected sum of conditional mean work charges for local resets on this task, given the profile. Then

$$W_{\mathrm{out}} \geq k_{\mathrm{B}}T \, \mathbb{E} \sum_{j=1}^{\tau} H\left(p_{XY_{j-1}}\right) \geq k_{\mathrm{B}}T H(p_+) \, \mathbb{E}\tau. \tag{47}$$

**Proof.** Copy the emitted value to the receiver, which retains the new state outside the reset boundary. Reversibly relabel the local register relative to the previous sign. Conditional on the sign and preceding history, a flip has probability $p_s$ by (36). The free-energy argument of Section 7 applies to that Bernoulli register on each requested sweep, and the request precedes the transition. Sum the nonnegative conditional mean bounds by truncation. Since $p_+ \leq p_- \leq 1 - p_+$ and entropy is symmetric and concave, $H(p_-) \geq H(p_+)$. This proves (47).

For fixed $d \in (0,1)$ the lower bound per sweep decreases to zero as $\gamma$ tends to zero. Dividing by $\gamma d^2$ instead gives a reliability cost scale asymptotic to $k_{\mathrm{B}}T(1 - d)\log(1/\gamma)/(2d^2)$ at fixed positive temperature. Rare transitions lower this ideal reset bound while increasing the number of sweeps needed for a reliable decision.

**Which information accumulates?** In Example 3 the mean posterior divergence per task is at most $d_i^2 n_i \sim 1/(\log i)^2$. It vanishes, yet Proposition 3 requires infinite total divergence. Conversely, if $w_i = 2^{-i}$ even perfect decisions earn at most one in total, although a probe of fixed positive reliability on each task supplies infinite information. Sharing one decision changes its stake while counting its evidence only once.

A lower bound on reset work can exclude a class of schedules. To prove feasibility on a physical device would also require an implementation with upper bounds for every charged operation, including hidden updates, retention, cooling and random-number generation.

## 12.5 When reset costs rule out even growth in expectation

**Corollary 7.** Assume the reset conditions of Proposition 4, $T_i \geq T_0 > 0$ and $d_i \leq d_* < 1$. On every requested sweep the bill includes at least the conditional mean local reset work given the profile, hidden sign and preceding history. All other charges are nonnegative and no recovered work is credited. The controller sees no private charges or balances, even indirectly through the actions available. Let $C$ denote the resulting lifetime bill. Define

$$e_0 = k_{\mathrm{B}} T_0 (1 - d_*) \log 2, \qquad C_{\min} = e_0 \sum_i \gamma_i \tau_i. \tag{48}$$

If $w_i \leq w_* < \infty$ as well, every policy satisfies

$$\sum_i \mathbb{E}\,[w_i |M_i|] \leq \frac{w_*}{e_0} \mathbb{E}C. \tag{49}$$

Thus finite expected expenditure precludes M, P and R. Even without an expected budget, the probability of finite expenditure together with P or R divergence is zero.

**Proof.** For $p = \gamma_i(1 - d_i)/2 \leq 1/2$, concavity gives $H(p) \geq 2p\log 2$. The conditional mean charge per request in (47) is therefore at least $e_0\gamma_i$. This bound holds for each preceding history, giving $C \geq C_{\min}$ on every path under the stipulated billing rule.

Given the profile, (39) bounds mean absolute conditional gain by the stake times the probability of at least one refresh. This probability is at most $\gamma_i \mathbb{E}[\tau_i \mid \mathcal{D}]$. Multiply by $w_*$, integrate and sum the nonnegative terms to obtain (49). Finite expected cost bounds every expected prefix score and makes the conditional gains absolutely summable almost surely.

For the pathwise claim, apply Theorem 3 to reference prices $a_i = 0$ and $c_i = e_0\gamma_i$. Then $F_i = e_0$ and $H_i \leq w_*$, so the common filter is empty for $L \geq \max(1, w_*/e_0)$. The converse transfers by $\{C < \infty\} \subseteq \{C_{\min} < \infty\}$, also after conditioning on a random profile. An inequality only between expected bills would not give this inclusion.

**Unbounded stakes.** The conclusion for R survives without a stake bound. With the same reference prices, $B_i = e_0/d_i^2 \geq e_0/d_*^2$. This excludes all tasks from the R test at sufficiently large thresholds. The estimate for M uses the upper bound on stakes.

**The two sensors at fixed temperature.** Write their common price as $c_0/i^2$ for fixed $c_0 > 0$. With $d = 1/2$, their respective per-sweep reset bounds are

$$k_{\mathrm{B}} T H(1/8), \qquad k_{\mathrm{B}} T H\left(1/(4i^2)\right) \sim \frac{k_{\mathrm{B}} T \log i}{2i^2}. \tag{50}$$

The first bound is a positive constant. The ratio of the second to the offered price grows as $k_{\mathrm{B}} T \log i/(2c_0)$. At any fixed $T > 0$ both bounds eventually exceed the price. Including local reset work therefore rules out M for both unit-stake families. The pathwise comparison applies to the bill for conditional mean work. Individual work fluctuations can fall below the bound.

# 13 Eight computational experiments

The tasks are synthetic, with $a = 0$, $d = 1/2$ and $w = 1$ unless specified. Correlated sensors start independently of the hidden sign. Appendix B describes how to reproduce each calculation.

## 13.1 Accuracy with independent and correlated observations

**Experiment 1. Independent majority.** Monte Carlo simulation used 200,000 binomial counts per length at success probability $3/4$. Each estimated accuracy was within one standard error of the exact probability $\left(1 + F_n(d)\right)/2$ from (31).

**Table** 4. Majority accuracy and signed gain. Standard errors refer to the simulated accuracy.

| Probes | Exact | Simulated | Std. error | Exact gain |
| :--- | ---: | ---: | ---: | ---: |
| 1 | 0.750000 | 0.750280 | 0.000968 | 0.500000 |
| 3 | 0.843750 | 0.843435 | 0.000813 | 0.687500 |
| 9 | 0.951073 | 0.950885 | 0.000483 | 0.902145 |
| 31 | 0.998698 | 0.998660 | 0.000082 | 0.997397 |

**Experiment 2. Paid Gibbs sweeps.** We simulated both spin updates on 200,000 paths per rate, split equally across the four initial states. Across 15 comparisons, the largest absolute difference between simulated and enumerated full-record MAP accuracy was 0.002284. At that checkpoint ($\gamma = 1/32$, 16 sweeps), the difference was 2.62 estimated standard errors. This is a pointwise diagnostic.

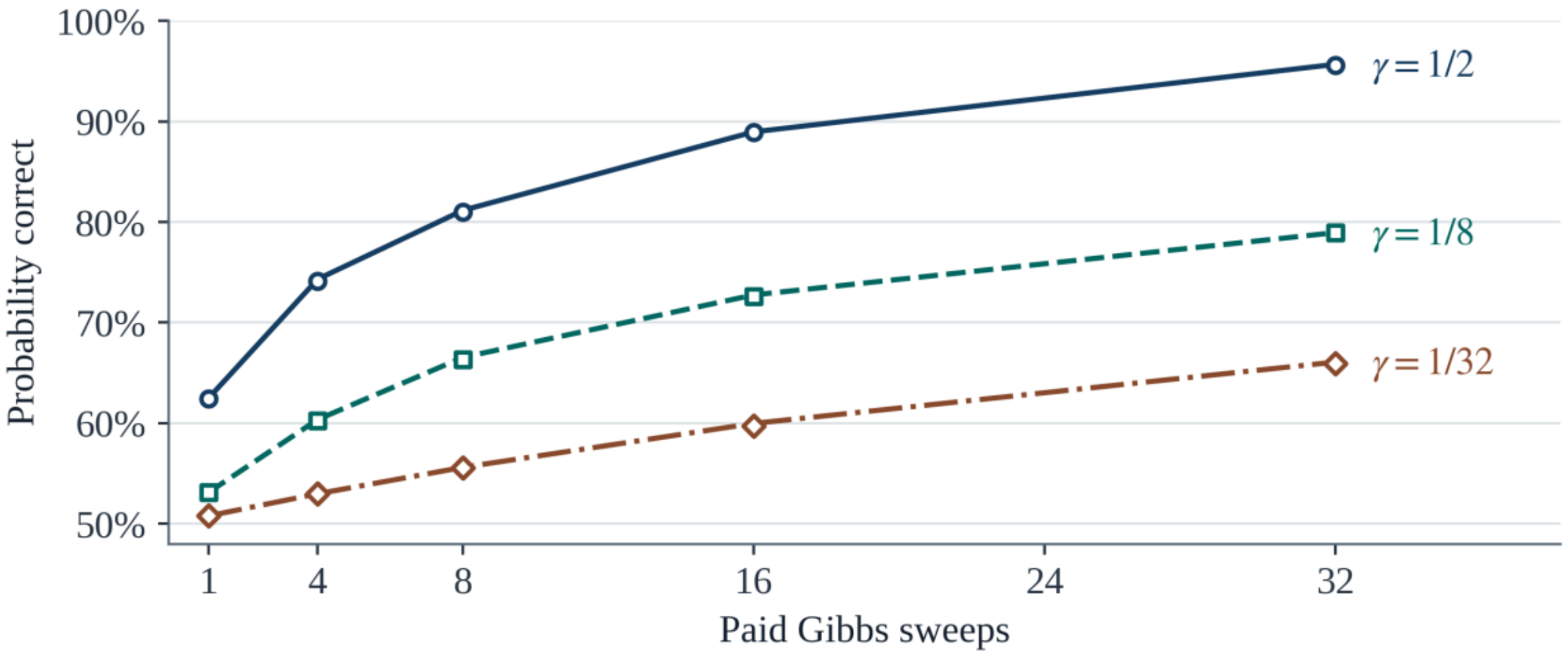

**Figure** 3. Lines connect enumerated MAP accuracies. Symbols show simulations. Each sensor has 75% equilibrium accuracy for a single readout. Checkpoints on a curve reuse the same paths.

At 32 sweeps, exact MAP accuracies were 0.95676, 0.78945 and 0.66074 in descending order of $\gamma$. Using only the last sign gave 0.75000, 0.74652 and 0.65949. Retaining earlier signs helped most at the highest refresh rate.

## 13.2 Equal equilibrium accuracy and the cost of sampling

**Experiment 3. Matched equilibrium sensors.** For each family in Theorem 4 we simulated 8,192 independent paths from the one-sweep law over $i = 2, \ldots, 4096$. Both schedules cost 0.644690 model units. For comparison, exact means sum $d\gamma_i$ and variances sum $1 - (d\gamma_i)^2$.

**Table** 5. Terminal scores. SD denotes standard deviation across paths. The last column gives the simulated fraction strictly above zero.

| $\gamma_i$ | Exact mean | Exact SD | Run mean | Run SD | $\Pr(S > 0)$ |
| --- | --- | --- | --- | --- | --- |
| $1/2$ | 1,023.750 | 61.960 | 1,023.525 | 61.873 | 1.0000 |
| $i^{-2}$ | 0.322 | 63.992 | 0.412 | 63.550 | 0.5010 |

The slow family has a positive mean, but its path standard deviation is about 64. Even the simulated mean has standard error 0.71. A terminal frequency alone cannot establish an almost-sure limit.

**Experiment 4. Declining prices.** Set $c_i = i^{-p}$ and $\gamma_i = 1/i$ for $i \geq 2$. Select $i = 2^j$ for $j = 1, \ldots, 64$ and follow the last of $i$ sweeps. We evaluated the exact transition law numerically for the first $m$ selections.

$$\mathbb{E}S_{2^m} = \frac{1}{2}\sum_{j=1}^{m}\left[1 - \left(1 - 2^{-j}\right)^{2^j}\right], \quad C_{1:2^m} = \sum_{j=1}^{m} 2^{(1-p)j}. \tag{51}$$

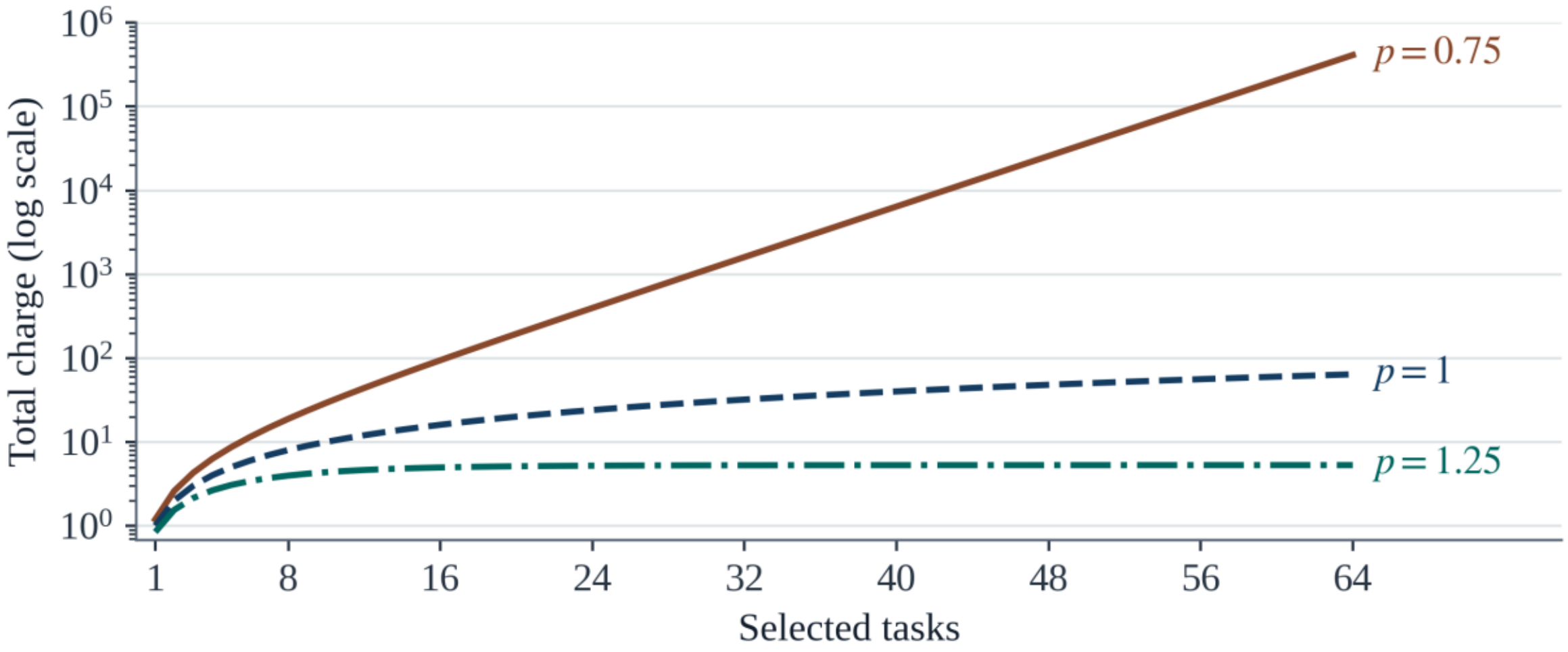

**Figure** 4. Cumulative charge for identical decisions. All three schedules earn 20.33637 in expectation through the 64th selection.

Charges there were 411,901.47, 64 and 5.28513 for $p = 0.75,1,1.25$. For $p > 1$ the infinite sum is $1/(2^{p-1} - 1)$. A sufficiently late start meets any positive cap, and the independent gains have means bounded away from zero. At $p \leq 1$, (44) excludes R even with adaptive stopping.

## 13.3 Sharing a decision and varying temperature

**Experiment 5. Shared evidence.** At $i = 2^j$ take $\gamma_i = 1/i$, $c_i = i^{-3/2}$ and $i$ sites worth $1/i$ each. For a shared sign, all sites use the last of $i$ sweeps. For independent signs, each uses one sweep. All decisions precede label revelation.

**Table** 6. Exact cumulative means and standard deviations. Both allocations pay the same charge.

| Levels | Charge | Shared mean | Shared SD | Separate mean | Separate SD |
|---|---:|---:|---:|---:|---:|
| 4 | 1.81066 | 1.36696 | 1.87914 | 0.46875 | 0.94963 |
| 16 | 2.40478 | 5.16548 | 3.78534 | 0.49999 | 0.98197 |
| 64 | 2.41421 | 20.33637 | 7.58511 | 0.50000 | 0.98198 |

The shared mean follows (51). Separate gains have level mean $1/(2i)$ and cumulative mean tending to $1/2$. Even interleaving probes cannot achieve M for independent sites. Reveal the policy seed and the other sites’ independent inputs to an analyst. Each request still precedes its refresh coin. Conditioning can only increase the mean absolute posterior, so (39) gives $w_i\mathbb{E}|M| \leq w_i\gamma_i\mathbb{E}\tau = i^{-2}\mathbb{E}\tau \leq c_i\mathbb{E}\tau$. Summing over sites bounds expected reward by expected expenditure.

**Experiment 6. Coupling strength.** Set $J = 0.55\beta$ and $K = \beta$. We enumerated the eight-sweep likelihoods at 12 dimensionless inverse model temperatures, comparing the full record, the last sign and a single equilibrium draw. No physical bath was varied.

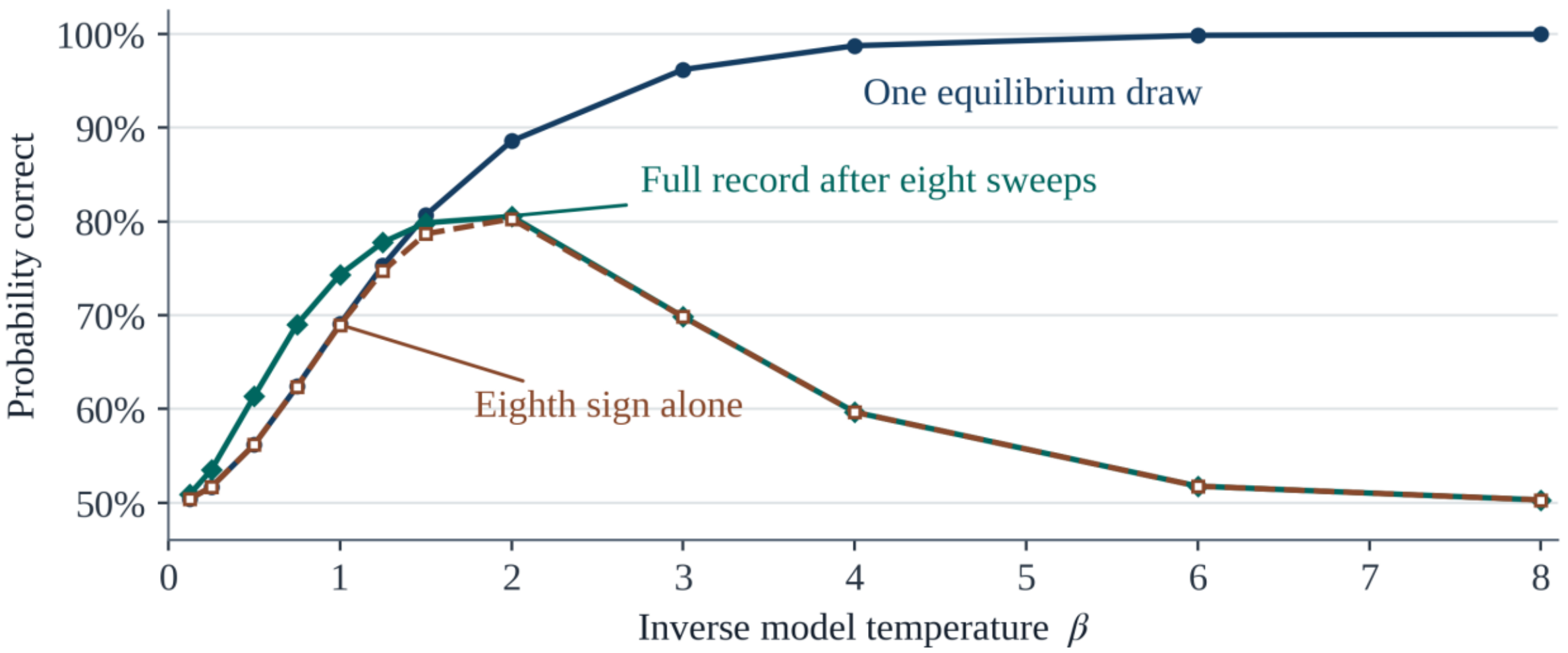

**Figure** 5. At strong coupling the chain rarely changes sign within eight sweeps. A readout drawn at equilibrium would require a different initialisation.

At $\beta = 2$, equilibrium and eight-sweep MAP accuracies were 0.88585 and 0.80545. At $\beta = 8$ they were 0.99985 and 0.50298. The scale $1/(\gamma d^2)$ reached its grid minimum of 9.17 at $\beta = 1.5$ and rose to 1,340.84 at $\beta = 8$. Minimising this scale and maximising accuracy at a fixed horizon can select different settings.

## 13.4 Experiment 7. The value of adaptive stopping

For a single unit stake, allow an expected four sweeps and at most twelve on any path. A fixed policy draws a count before seeing the paid observations. An adaptive policy can stop after each observation. Both can skip, randomise and use the full observed record for the final choice. We solved this finite optimisation using exact rational arithmetic.

**Proposition 5.** Write $z = Y_t \mathbb{E}[X \mid Y_0, \ldots, Y_t]$ with $z_0 = 0$. For a nonnegative price $\lambda$ per sweep, put $A = 1 - \gamma/2$ and $b = \gamma d/2$. The probability $p$ of a repeat and the two possible updated alignments are

$$p = A + bz, \qquad z_+ = \frac{Az+b}{p}, \qquad z_- = \frac{d-z}{1-dz}. \tag{52}$$

For $h$ sweeps remaining, the optimal expected gain less the price of future observations satisfies $V_0(z) = |z|$ and

$$V_h(z) = \max\{|z|, -\lambda + pV_{h-1}(z_+) + (1-p)V_{h-1}(z_-)\}. \tag{53}$$

The constrained adaptive optimum equals $\min_{\lambda \geq 0}[V_{12}(0) + 4\lambda]$.

**Proof.** For the old alignment sign $r = XY_t$, the repeat probability is $A + br$. Its conditional mean after a repeat is $(Az + b)/p$. After a change, reweight by $1 - A - br$ and reverse the sign to get $z_-$. Thus the state suffices. Stopping earns $|z|$ by choosing the posterior sign. Backward induction gives (53). The finite decision tree admits finitely many deterministic policies. Randomising between them gives the convex hull of their expected costs and rewards. A supporting line to its upper budget frontier at four sweeps gives a nonnegative price and equality in the dual bound. Mixing the two extreme maximisers on that line attains the budget whenever its slope is positive.

**Table** 7. Optimal signed gain at equal expected cost. The increase is relative to the fixed policy. Where two counts appear they have equal probability.

| $\gamma$ | Fixed gain | Adaptive | Difference | Increase | Fixed count |
|---|---:|---:|---:|---:|---:|
| 1/4 | 0.344360 | 0.374393 | 0.030033 | 8.72% | 4 |
| 3/4 | 0.601748 | 0.708307 | 0.106559 | 17.71% | 3 or 5 |
| 1 | 0.740234 | 0.841502 | 0.101268 | 13.68% | 3 or 5 |

For $\gamma = 1/4$ the supporting price is $39195/701642$. Stopping on ties and continuing on ties give expected counts bracketing four. Mixing with probability $12884901888/12918853955$ on the longer policy attains $291751/779264$, equal to the dual bound. The fixed rule earns $2821/8192$. Appendix B verifies both results independently.

Adaptation gains value because some records settle the action earlier than others. The ranking in the table concerns three specified channels under an expected budget and a common cap. Neither the gain nor the percentage increase is a guarantee for other learning problems.

## 13.5 Experiment 8. Measured CPU time and calculated reset work

The alternating sampler draws hidden and visible signs. The direct sampler draws only the visible sign from (36). Both use the clamped state internally. Their transition probabilities agreed within $10^{-14}$ for every input pair at both rates.

**Analytical bound.** Let $W$ be the expected count of aligned preceding signs over $n = 32$ sweeps. Summing the alignment probabilities from Section 11.2 and applying (47) gives

$$W = \frac{n(1+d)}{2} - \frac{d[1-(1-\gamma)^n]}{2\gamma}, \quad W_{\text{out}} \geq k_{\text{B}}T[WH(p_+) + (n - W)H(p_-)]. \tag{54}$$

The calculation uses $T = 300$ K and $k_{\text{B}} = 1.380649 \times 10^{-23}$ J/K.

**Timing and simulation.** Five runs per setting each used 131,072 simulated paths balanced across the four initial states. We measured CPU and elapsed time for sampling and recording visible outputs. Electrical energy was unmeasured.

**Table** 8. Uniform draws and median process time per run, mean final-sign accuracy and calculated output-reset lower bound per trajectory.

| Sampler | $\gamma$ | Draws | CPU ms | Accuracy | Bound (J) |
|:---|---:|---:|---:|---:|---:|
| Alternating | 1/2 | 8,388,608 | 56.036 | 0.74942 | $6.00 \times 10^{-20}$ |
| Direct | 1/2 | 4,194,304 | 22.909 | 0.74973 | $6.00 \times 10^{-20}$ |
| Alternating | 1/32 | 8,388,608 | 48.807 | 0.65961 | $9.61 \times 10^{-21}$ |
| Direct | 1/32 | 4,194,304 | 24.046 | 0.65831 | $9.61 \times 10^{-21}$ |

The conditional entropies total 20.88645 and 3.34642 bits. At the smaller $\gamma$, persistence reduces conditional entropy and slows acquisition. A hypothetical extra 1 fJ per sweep adds 32 fJ per trajectory, more than 500,000 times even the larger bound. This sensitivity calculation illustrates how easily omitted costs can dominate.

**Physical comparison.** Jun, Gavrilov and Bechhoefer report an extrapolated erasure work of $(0.71 \pm 0.03)k_{\text{B}}T$ in a feedback trap for a symmetric bit, consistent with $k_{\text{B}}T\log 2$.[20] Their apparatus provides a test of the thermodynamic reference scale. It cannot calibrate the joules consumed by a numerical sampler on a CPU.

The direct sampler halved the draw count. Its median CPU time was lower at both rates in this benchmark. The two samplers have the same output law and local reset bound.

[20] Jun, Gavrilov and Bechhoefer, “High-Precision Test” (2014), table I, full erasure protocol.

# 14 What the results establish

## 14.1 Reward, information and cost

For a finite target, the independent model gives a price through (29) and (30). For an infinite horizon, the answer depends on what must grow. An expected score can diverge through rare, expensive decisions. The conditional score can diverge by accumulating small advantages at commitment. The realised score can still oscillate indefinitely, as the example in Section 10 demonstrates.

When stakes stay bounded away from zero, the cost of reliable evidence determines whether realised divergence is possible. For a fixed profile the combined cost $a_i + c_i/(\gamma_i d_i^2)$ must approach zero along some subsequence. For random profiles, the probability of this event is exactly the maximum chance of realised divergence under any positive hard cap. A failing set of positive probability prevents an almost-sure guarantee. Only failure on almost every profile rules out all positive chances of success at finite cost. For shrinking stakes the eligible tasks must also carry enough aggregate reward.

The two Boltzmann sensors isolate the effect of acquiring fresh evidence. Their equilibrium accuracies agree, but the same abstract expenditure supports radically different scores. If the bill covers local reset at a fixed positive temperature, the assumed prices eventually fail for both sensors. Under the conditions of Corollary 7, the expected reward of every finite prefix is then bounded by the same multiple of expected lifetime expenditure.

## 14.2 Scope for reinforcement learning

The model describes partially observed decisions with known dynamics and terminal feedback. A controller can take the same action rule forever at $5/8$ accuracy, earning a quarter of a unit per task on average. Unbounded cumulative reward therefore says nothing by itself about improvement in the policy, the accuracy of individual decisions or the intelligence of the controller.

Unknown reliability would require calibration and a way to distinguish persistent signals from reliable ones. When signs persist between tasks, past labels change the prior. Learning a representation may also carry information between tasks that share no single sign. These settings would require a separate account of what is learned, what is reused and what the learner pays to maintain it.

## 14.3 Conclusion

The main result classifies three forms of cumulative reward under one lifetime budget. It separates the price of entering a task from the price of reliable evidence, including when observations are correlated. Converting a feasible schedule into a physical energy guarantee requires prices that cover the operations used to implement it.

# Appendix A Numerical certificates and checks

## A.1 A certificate at four joules

For a vector of three thresholds or three batch sizes, the entries refer to tasks A, B and C respectively. Each row of Table 9 specifies two schedules tied at a positive price and the probability of choosing the second one.

**Table** 9. Exact mixture certificates. Both mixtures spend 4 J in expectation.

| Decision rule | Schedule 1 | Schedule 2 | Probability of 2 | Mean gain |
| --- | ---: | ---: | ---: | ---: |
| Sequential | (1, 2, 5) | (2, 2, 5) | $20842/52635$ | 5.160205 |
| Fixed batch | (1, 5, 17) | (1, 5, 19) | $1/2$ | 4.407566 |

For sequential stopping the common price is $32/55$. The two schedules have charges $12147/3190$ and $465633/108460$ J. Substitution into (28) gives local maxima $17/55$, $6408/7975$ and $5204/3025$. The mixed gain equals the dual value $452679/87725$.

For fixed batches the common price is $391982063616/762939453125$. Substitution in (31) and enumeration up to the stated price cutoff give unique maximisers 1 and 5 on the first two tasks and the tie 17, 19 on the third. The charges are 3.9 and 4.1 J. The resulting gain is $33627059598041/7629394531250$. These prices and probabilities suffice to reconstruct the comparison without simulation.

## A.2 Independent calculation

We checked (26) by solving the finite absorbing random-walk recurrences. Conditional on the true sign being positive, let $P = (1 + d)/2$. At interior states $j$ between $-k$ and $k$, let $v_j$ denote the probability of exit at the upper endpoint and $t_j$ the mean time to exit. Solve

$$v_j = Pv_{j+1} + (1 - P)v_{j-1}, \qquad t_j = 1 + Pt_{j+1} + (1 - P)t_{j-1}. \tag{55}$$

The boundary values are $v_{-k} = 0$, $v_k = 1$ and $t_{-k} = t_k = 0$. We compared $w(2v_0 - 1)$ and $a + ct_0$ with (26) for all 288 positive thresholds up to the rounded-up cutoffs at price 0.05. Absolute discrepancies were below $10^{-10}$ gain units and $10^{-9}$ J.

## A.3 Declarations

**Funding and interests.** No external funding was received. The author declares no competing interests.

**Data and code availability.** All tasks are synthetic. Python scripts, numerical results and verification routines for the three-task calculation and all eight experiments are publicly available at https://github.com/koffka-lab/finite-energy-paid-observations (commit 16cac5e). Appendix B describes how to reproduce the results.

**Generative AI assistance.** None.

# Appendix B Reproducing the eight experiments

The companion archive includes a single entry point, **run.py**. Run **python run.py** in the extracted directory with NumPy installed. The runner checks 12 numerical tables and the rational certificates. It verifies each timing summary against its five trials. Timings vary across runs. To regenerate the figures with Matplotlib, run **python run.py --output my_run --figures** with a new output directory.

## B.1 Random streams and sampling conventions

The eight studies ran with Python 3.12.16 and NumPy 2.3.5. The reported processor was an AMD EPYC 9V74. Random draws used NumPy’s Generator with PCG64 and SeedSequence on the integer lists below. A sign is positive when a uniform draw is below its positive probability. Each vector covers paths in order.

**Experiment 1.** Use seed $[1,n]$ for a vector of binomial counts with arguments $(n,0.75)$.

**Experiment 2.** Use $[2,1/\gamma]$ and equal blocks of initial $(X,Y_0)$ in the order $(++,+-,-+,--)$. Draw a hidden vector followed by a visible vector at each sweep. Use the inverse couplings of Lemma 3. Half the posterior log odds after $n$ sweeps is

$$\sum_{j=1}^{n} Y_j \left[ \mathbf{1}_{\{Y_j \neq Y_{j-1}\}} \operatorname{arctanh} d + \mathbf{1}_{\{Y_j = Y_{j-1}\}} \operatorname{arctanh} \frac{\gamma d}{2-\gamma} \right]. \tag{56}$$

Round this sum to 11 decimal places and score ties as half correct. Evaluate at 1, 4, 8, 16 and 32 sweeps.

For each checkpoint let $s_h^2$ be the sample variance of the correctness scores in initial group $h$. Each group has 50,000 independent paths. The standard error of the equally weighted mean is estimated by $\frac{1}{4}\sqrt{\sum_{h=1}^{4} s_h^2/50000}$. The archived **stratified_se** ranges from 0.000278 to 0.000993. The field **se** pools scores across groups and includes between-group variation. Experiment 2 uses the stratified estimate.

**Experiment 3.** Use seeds $[3,0]$ and $[3,1]$ in Table 5 order, drawing one uniform vector per task. Add one when the draw is below $(1+\gamma_i d)/2$ and subtract one otherwise.

**Experiment 8.** Use $[81232,g,m,r]$ for zero-based rate, method and repetition indices. Rate order is $1/2,1/32$ and method order is alternating, direct. Use equal initial blocks in the reverse order to Experiment 2. Each sign uses a precomputed probability and a double-precision uniform draw. Alternate method order after 4,096-path warm-ups. Measure process time for updates and writing the output array. Exclude table construction, initialisation and analysis. Timing varies across runs.

## B.2 Evaluating a full record

For Experiments 2 and 6, fix $Y_0 = +1$ by symmetry. Start with mass $1/2$ on each hidden sign. Branch on both outputs using (36). Merge histories by last sign, signed sum of repeats and flip count. Flips alternate, so (56) is constant within a group. Sum the larger hidden-sign mass in each group for MAP accuracy. Total mass agreed with one to $10^{-12}$ and last-sign accuracy with Section 11.2 to $10^{-11}$.

## B.3 Numerical stability and independent checks

**Experiments 4–6.** Evaluate the summand in (51), including the factor one half, as $-\mathrm{expm1}\left(i\mathrm{log1p}(-1/i)\right)/2$ for $i = 2^j$. This prevents rounding $1 - 1/i$ to one at large indices. If that mean is $u_j$, shared variance at level $j$ is $1 - u_j^2$. Separate variance is $[1 - (d/i)^2]/i$. Sum over independent levels before taking square roots. For Experiment 6 use the grid

$$\beta \in \{0.125,0.25,0.5,0.75,1,1.25,1.5,2,3,4,6,8\}. \tag{57}$$

At each grid point compute $d, \gamma$ from (36) and run the likelihood recursion in Section B.2. The conditional means from the two spin updates and the reduced kernel agreed within $10^{-11}$ for each hidden state and previous sign.

**Experiment 7.** At each node include the stop point $(0, |z|)$. For every pair of child vertices $(c_+, g_+)$ and $(c_-, g_-)$ form

$$(1 + pc_+ + (1 - p)c_-,\ pg_+ + (1 - p)g_-). \tag{58}$$

Keep the upper concave boundary, discarding dominated points. This suffices because a linear price selects an extreme point on each child frontier. At the root the three adaptive frontiers have 48, 34 and 13 vertices in Table 7 order. The supporting slopes for the last two rows are $303516146115/5615263634788$ and $7227/134918$. For the fixed rule take the upper hull over counts zero through twelve.

A second calculation propagated integer likelihoods on the unmerged tree for both starting signs, using a common transition denominator of four times the denominator of $\gamma$. At each stated price, stopping and continuing on ties recovered the two extreme optimal costs. Interpolating to four reproduced all three adaptive gains exactly. Checking all feasible lotteries over at most two counts reproduced the fixed gains. Two counts suffice by the same supporting-line argument as in Proposition 5.

**Experiment 8.** Independently set $u_0 = 1/2$ and iterate $u_{j+1} = u_j(1 - p_+) + (1 - u_j)p_-$. Summing $u_j H(p_+) + (1 - u_j)H(p_-)$ from $j = 0$ to 31 matched the entropy in (54) within $10^{-12}$ nats. The conditional flip probabilities, final accuracies and empirical mean entropies provided additional checks. Kernel discrepancies use absolute tolerance $10^{-14}$ to allow rounding near zero. The per-run time ranges in milliseconds were 41.95–71.47, 21.94–39.50, 44.78–52.98 and 21.43–32.37 in Table 8 order.

# References

Boyarskaya, M., and P. Ipeirotis. 2024. Full Characterization of Adaptively Strong Majority Voting in Crowdsourcing. Collective Intelligence Conference, CI ’24, 41–62. ACM.

Boyd, A. B., D. Mandal, and J. P. Crutchfield. 2018. Thermodynamics of Modularity: Structural Costs Beyond the Landauer Bound. Physical Review X 8, 031036.

Dabelow, L., and M. Ueda. 2022. Three Learning Stages and Accuracy–Efficiency Tradeoff of Restricted Boltzmann Machines. Nature Communications 13, 5474.

del Rio, L., J. Åberg, R. Renner, O. Dahlsten, and V. Vedral. 2011. The Thermodynamic Meaning of Negative Entropy. Nature 474, 61–63.

Dufour, F., and A. Genadot. 2020. A Convex Programming Approach for Discrete-Time Markov Decision Processes under the Expected Total Reward Criterion. SIAM Journal on Control and Optimization 58 (4), 2535–2566.

Durrett, R. 2019. Probability: Theory and Examples. 5th ed. Cambridge University Press.

Dyson, F. J. 1979. Time without End: Physics and Biology in an Open Universe. Reviews of Modern Physics 51, 447–460.

Everitt, T., V. Krakovna, L. Orseau, and S. Legg. 2017. Reinforcement Learning with a Corrupted Reward Channel. Proceedings of IJCAI, 4705–4713.

Ferrari, L., Q. Zhao, and A. Scaglione. 2017. Utility Maximizing Sequential Sensing Over a Finite Horizon. IEEE Transactions on Signal Processing 65 (13), 3430–3445.

Gavrilov, M., R. Chétrite, and J. Bechhoefer. 2017. Direct Measurement of Weakly Nonequilibrium System Entropy Is Consistent with Gibbs-Shannon Form. Proceedings of the National Academy of Sciences 114 (42), 11097–11102.

Gong, X., and J. Zhang. 2026. The Cost of Information: Phase Transitions in Contextual Bandits with Paid Observations. PMLR 306, 36013–36044.

Gyori, B. M., and D. Paulin. 2016. Hypothesis Testing for Markov Chain Monte Carlo. Statistics and Computing 26, 1281–1292.

Heess, N., D. Silver, and Y. W. Teh. 2013. Actor-Critic Reinforcement Learning with Energy-Based Policies. Proceedings of EWRL, PMLR 24, 45–58.

Hoeffding, W. 1963. Probability Inequalities for Sums of Bounded Random Variables. Journal of the American Statistical Association 58 (301), 13–30.

Hu, W., and P. I. Frazier. 2016. Bayes-Optimal Effort Allocation in Crowdsourcing: Bounds and Index Policies. Proceedings of AISTATS, PMLR 51, 324–332.

Immorlica, N., I. A. Kash, and B. Lucier. 2021. Buying Data over Time: Approximately Optimal Strategies for Dynamic Data-Driven Decisions. ITCS, LIPIcs 185, 77:1–77:14.

Jia, Z., G. Li, A. Rakhlin, A. Sekhari, and N. Srebro. 2023. When Is Agnostic Reinforcement Learning Statistically Tractable? Advances in Neural Information Processing Systems 36, 27820–27879.

# References (continued)

Jun, Y., M. Gavrilov, and J. Bechhoefer. 2014. High-Precision Test of Landauer’s Principle in a Feedback Trap. Physical Review Letters 113, 190601.

Kabanov, Yu. M., and D. O. Kramkov. 1998. Asymptotic Arbitrage in Large Financial Markets. Finance and Stochastics 2, 143–172.

Kelly, J. L., Jr. 1956. A New Interpretation of Information Rate. Bell System Technical Journal 35 (4), 917–926.

Krauss, L. M., and G. D. Starkman. 2000. Life, the Universe, and Nothing: Life and Death in an Ever-expanding Universe. Astrophysical Journal 531, 22–30.

Lattimore, T., M. Hutter, and P. Sunehag. 2013. The Sample-Complexity of General Reinforcement Learning. Proceedings of ICML, PMLR 28 (3), 28–36.

Li, X., Y. Chen, X. Chen, J. Liu, and Z. Ying. 2021. Optimal Stopping and Worker Selection in Crowdsourcing: An Adaptive Sequential Probability Ratio Test Framework. Statistica Sinica 31, 519–546.

Sagawa, T., and M. Ueda. 2009. Minimal Energy Cost for Thermodynamic Information Processing: Measurement and Information Erasure. Physical Review Letters 102, 250602. Erratum 106, 189901 (2011).

Sallans, B., and G. E. Hinton. 2004. Reinforcement Learning with Factored States and Actions. Journal of Machine Learning Research 5, 1063–1088.

Schur, F., J. Lago, and T. Fiez. 2026. The Price of Knowledge: Optimal Algorithms for Costly Bandits. Proceedings of UAI, PMLR 337, 6064–6090.

Sethi, A., K. S. Sagar, S. Agrawal, D. Basu, and P. N. Karthik. 2026. Asymptotically Optimal Sequential Testing with Markovian Data. arXiv:2602.17587.

Skoge, M., Y. Meir, and N. S. Wingreen. 2011. Dynamics of Cooperativity in Chemical Sensing among Cell-Surface Receptors. Physical Review Letters 107, 178101.

Tosh, C. 2016. Mixing Rates for the Alternating Gibbs Sampler over Restricted Boltzmann Machines and Friends. Proceedings of ICML, PMLR 48, 840–849.

Tucker, A. D., C. Biddulph, C. Wang, and T. Joachims. 2023. Bandits with Costly Reward Observations. Proceedings of UAI, PMLR 216, 2147–2156.

Vovk, V. 2009. Merging of Opinions in Game-Theoretic Probability. Annals of the Institute of Statistical Mathematics 61, 969–993.

Wald, A., and J. Wolfowitz. 1948. Optimum Character of the Sequential Probability Ratio Test. Annals of Mathematical Statistics 19 (3), 326–339.

Wolpert, D. H. 1996. The Lack of a Priori Distinctions Between Learning Algorithms. Neural Computation 8 (7), 1341–1390.

Wolpert, D. H., and W. G. Macready. 1997. No Free Lunch Theorems for Optimization. IEEE Transactions on Evolutionary Computation 1 (1), 67–82.